\documentclass{article}

\PassOptionsToPackage{numbers, compress}{natbib}
\usepackage[main, final]{neurips_2026}

\usepackage[utf8]{inputenc}
\usepackage[T1]{fontenc}
\usepackage{url}
\usepackage{hyperref}
\makeatletter
\renewcommand{\@noticestring}{%
  \raggedright
  Code: \url{https://github.com/OliverZ-dot/route-aware-ffn}\par
  Project page: \url{https://oliverz-dot.github.io/what-transformer-ffns-never-see/}\par
  \vspace{0.35em}%
  \@trackname
}
\makeatother
\hypersetup{
  colorlinks=true,
  linkcolor=blue!55!black,
  citecolor=blue!55!black,
  urlcolor=blue!70!black,
}
\usepackage{booktabs}
\usepackage{placeins}
\usepackage{makecell}
\usepackage{amsfonts}
\usepackage{nicefrac}
\usepackage{microtype}
\usepackage{xcolor}

\usepackage{amsmath}
\usepackage{amssymb}
\usepackage{amsthm}
\usepackage{mathtools}

\usepackage{enumitem}

\usepackage{graphicx}
\graphicspath{{figures/}}
\usepackage{subcaption}
\usepackage{multirow}
\usepackage{tikz}
\usetikzlibrary{arrows.meta, positioning, calc, backgrounds, fit, shapes.geometric}
\usepackage{pgfplots}
\usepgfplotslibrary{fillbetween, colormaps, groupplots}
\pgfplotsset{compat=1.18}

\usepackage{algorithm}
\usepackage{algorithmic}
\usepackage{listings}
\theoremstyle{definition}
\newtheorem{theorem}{Theorem}
\newtheorem{proposition}{Proposition}
\newtheorem{corollary}{Corollary}

\theoremstyle{remark}
\newtheorem*{remark}{Remark}

\newcommand{\bfalpha}{\boldsymbol{\alpha}}
\newcommand{\bfdelta}{\boldsymbol{\delta}}
\newcommand{\bfu}{\mathbf{u}}
\newcommand{\bfV}{\mathbf{V}}
\newcommand{\bfy}{\mathbf{y}}
\newcommand{\bfr}{\mathbf{r}}

\newcommand{\calS}{\mathcal{S}}

\newcommand{\RR}{\mathbb{R}}
\newcommand{\TopK}{\mathrm{Top}\text{-}k}

\tikzset{
  stdbox/.style={draw, rounded corners=2pt, fill=gray!15,
    minimum height=0.62cm, minimum width=1.55cm,
    font=\small, align=center, inner sep=3pt},
  rabox/.style={draw, rounded corners=2pt, fill=blue!15,
    minimum height=0.62cm, minimum width=1.55cm,
    font=\small, align=center, inner sep=3pt},
  losttag/.style={draw=red!70!black, rounded corners=2pt, fill=red!10,
    minimum height=0.55cm, minimum width=0.9cm,
    font=\scriptsize\bfseries, text=red!80!black, align=center},
  garr/.style={->, >=stealth, semithick},
  barr/.style={->, >=stealth, semithick, blue!65!black},
}

\pgfplotsset{
  every axis/.append style={
    tick label style={font=\small},
    label style={font=\small},
    legend style={font=\small},
    title style={font=\small\bfseries},
  }
}

\title{What Transformer FFNs Never See: Theory, Diagnosis, and Lightweight Remediation}

\author{%
  Tinghe~Zhang \\
  Tsinghua University \\
  Shanghai Qizhi Institute \\
  \texttt{zhangtinghe5@gmail.com} \\
  \And
  Yucheng~Xiao \\
  HITSZ \\
  \texttt{20236673@stu.neu.edu.cn} \\
  \And
  Alex~Lamb \\
  Tsinghua University \\
  Shanghai Qizhi Institute \\
  \texttt{lambalex@tsinghua.edu.cn} \\
}

\begin{document}
\maketitle

%===========================================================================
\begin{abstract}
  In Transformer attention, distinct weight vectors can yield the same aggregated representation. When the value matrix has rank at most $n-2$, routes with different dominant source tokens collide on a positive-measure set, a condition met by over 97\% of BERT-Base attention heads. The feed-forward layer then receives identical inputs and must produce identical outputs, which limits computation that depends on the attention source, including multi-hop reasoning, attribution, and retrieval. Depth, width, and data cannot compensate, because the routing weights are discarded before that layer. We call this structural loss routing non-identifiability. In BERT-Base it suppresses at least 107 routing dimensions, over 84\% of the degrees of freedom, before any feed-forward computation. On the Routing Reconstruction Task, standard Transformers reach 31.4\% source-identification accuracy and oracle routing statistics reach 94.6\%. Route-Aware FFN appends four compact routing statistics to each feed-forward block at under 1.1\% extra parameters and recovers over 75\% of that oracle gain. At 110M scale it improves language modelling and translation, with multi-hop gains 6 times the single-hop gains. At 7B scale on Llama-2-7B and Mistral-7B, gains on MuSiQue, HotpotQA, and GSM8K exceed a parameter-matched rank-32 QLoRA baseline, while broader reasoning metrics move less, in line with routing sensitivity.
\end{abstract}

%===========================================================================
\section{Introduction}
%===========================================================================

The Transformer \citep{vaswani2017attention} has become the dominant architecture
across language, vision, and multimodal learning. Its intra-layer design pairs two
complementary modules: a multi-head self-attention (MHA) layer that
determines where to gather information from, and a feed-forward
network (FFN) that determines what to do with the result.

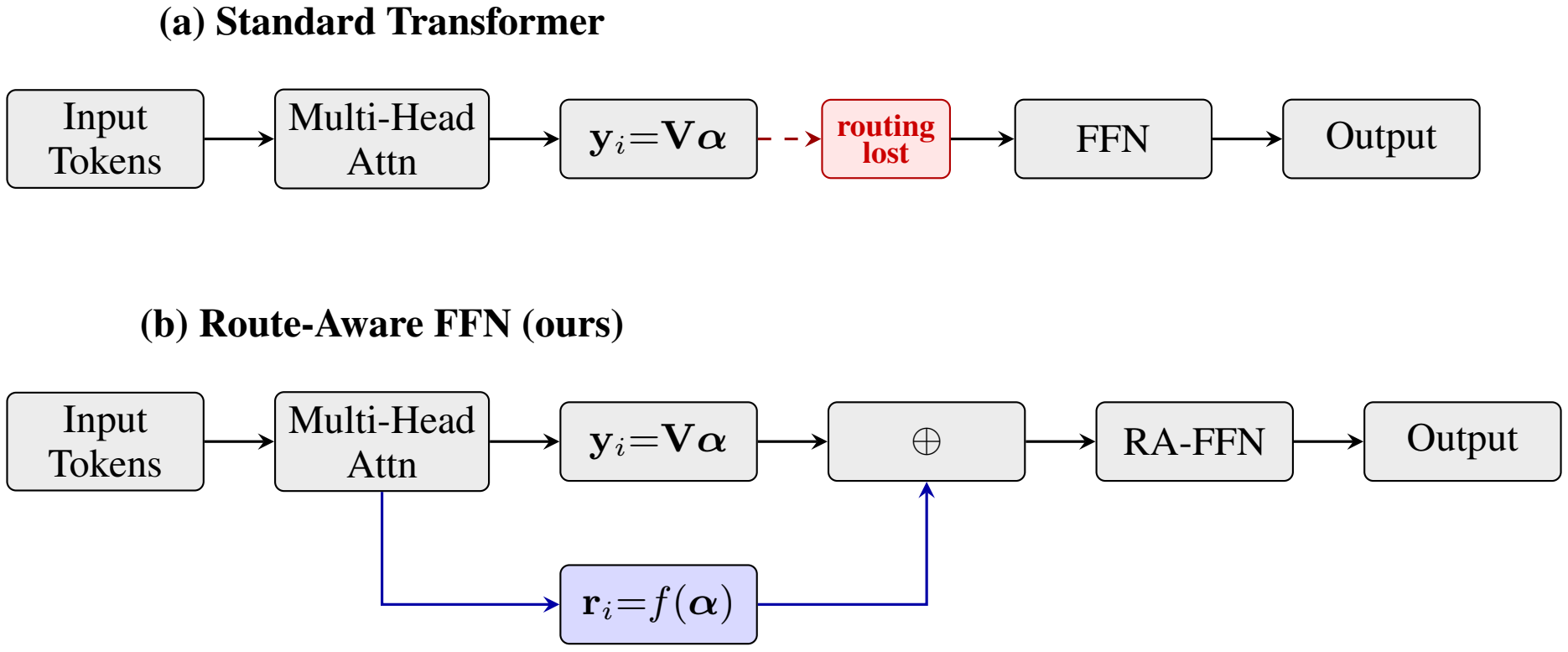
\begin{figure}[t]
\centering
\begin{tikzpicture}[node distance=0.18cm and 0.55cm]
  % ---- (a) Standard pipeline ----
  \node[stdbox] (a_in) {Input\\Tokens};
  \node[stdbox, right=0.55cm of a_in] (a_mha) {Multi-Head\\Attn};
  \node[stdbox, right=0.55cm of a_mha] (a_agg) {$\bfy_i{=}\bfV\bfalpha$};
  \node[losttag, right=0.50cm of a_agg] (a_x) {\textbf{routing}\\[-2pt]\textbf{lost}};
  \node[stdbox, right=0.50cm of a_x] (a_ffn) {FFN};
  \node[stdbox, right=0.55cm of a_ffn] (a_out) {Output};

  \draw[garr] (a_in)  -- (a_mha);
  \draw[garr] (a_mha) -- (a_agg);
  \draw[garr,red!60!black,dashed] (a_agg) -- (a_x);
  \draw[garr] (a_x)   -- (a_ffn);
  \draw[garr] (a_ffn) -- (a_out);

  \node[above=0.25cm of a_mha, font=\small\bfseries] (la) {(a) Standard Transformer};

  % ---- (b) RA-FFN pipeline ----
  \node[stdbox, below=1.6cm of a_in]  (b_in)  {Input\\Tokens};
  \node[stdbox, right=0.55cm of b_in]  (b_mha) {Multi-Head\\Attn};
  \node[stdbox, right=0.55cm of b_mha] (b_agg) {$\bfy_i{=}\bfV\bfalpha$};
  \node[rabox,  below=0.65cm of b_agg] (b_ri)  {$\bfr_i{=}f(\bfalpha)$};
  \node[stdbox, right=0.55cm of b_agg] (b_add) {$\oplus$};
  \node[stdbox, right=0.55cm of b_add] (b_ffn) {RA-FFN};
  \node[stdbox, right=0.55cm of b_ffn] (b_out) {Output};

  \draw[garr] (b_in)  -- (b_mha);
  \draw[garr] (b_mha) -- (b_agg);
  \draw[garr] (b_agg) -- (b_add);
  \draw[garr] (b_add) -- (b_ffn);
  \draw[garr] (b_ffn) -- (b_out);
  % routing branch
  \draw[barr] (b_mha.south) |- (b_ri.west);
  \draw[barr] (b_ri.east)   -| (b_add.south);

  \node[above=0.25cm of b_mha, font=\small\bfseries] {(b) Route-Aware FFN (ours)};
\end{tikzpicture}
\caption{%
  \textbf{Routing non-identifiability and its remedy.}
  (a)~In a standard Transformer, the attention weights $\bfalpha$ are consumed
  by the aggregation and discarded: the FFN receives only $\bfy_i$, from which
  routing provenance is irrecoverable.
  (b)~RA-FFN retains a compact routing-statistics vector
  $\bfr_i = f(\bfalpha)$ and injects it into the FFN's input via a lightweight
  projection (Sec.~\ref{sec:raffn}; modest FFN-side parameter cost).
}
\label{fig:overview}
\end{figure}

The attention output at position~$i$ is
\begin{equation}
  \bfy_i = \sum_{j=1}^{n} \alpha_{ij} \mathbf{v}_j, \label{eq:attn}
\end{equation}
a linear convex combination of value vectors. This single vector $\bfy_i$ is
all the FFN ever sees. The weights $\{\alpha_{ij}\}$, which encode
how information was gathered, are discarded before the FFN is invoked
(Figure~\ref{fig:overview}).

\paragraph{Core question.}
Can $\bfy_i$ alone carry sufficient information for any task that the full
routing configuration $(\bfalpha_i, \bfV)$ could support? The answer is no. In
standard multi-head attention, each head $h$ computes
$y_i^{(h)} = V_h \alpha_i^{(h)}$ where $V_h \in \mathbb{R}^{d_h \times n}$ and
$d_h = d/H$. For any input with $n > d_h$ (satisfied by virtually all practical
sequences), the map $\alpha \mapsto V_h \alpha$ is structurally
non-injective: its kernel intersected with the simplex hyperplane
$H = \{\delta : \mathbf{1}^\top \delta = 0\}$ has dimension at least
$n - 1 - d_h$. This is not a consequence of training or embedding geometry; it
is a direct implication of the architecture's dimensional structure. As a
result, distinct routing configurations necessarily produce identical aggregated
representations on a positive-measure set. We call this routing
non-identifiability.

\paragraph{Why it matters.}
Non-identifiability has two structural consequences.
(1)~Identifiability ceiling: routing-equivalent configurations share
the same $\bfy_i$, so no function of $\bfy_i$ can separate them; scaling
depth, width, or data cannot compensate~\citep{chen2026effective} because the routing weights are
discarded before the FFN is reached.
(2)~Routing-provenance bottleneck: any computation that requires
knowing which source tokens dominated the attention from $\bfy_i$ alone faces
an information-theoretic limit, since that signal is absent from the FFN input
by construction.

Fortunately, the missing information is available in the attention tensors
computed earlier in the same forward pass. Augmenting the FFN's input with a
compact routing-statistics vector, at modest parameter cost (Sec.~5), substantially
improves routing-sensitive tasks without harming standard benchmarks.

\paragraph{Contributions.}
\begin{enumerate}[leftmargin=1.5em, topsep=2pt, itemsep=1pt]
  \item \textbf{Theory} (\S3): The core observation is elementary: each
    attention head maps $n$ routing weights into a $d_h$-dimensional vector,
    and since $d_h < n$ always (e.g., $d_h{=}64$, $n{=}128$ in BERT-Base),
    rank-nullity guarantees that at least $n{-}d_h$ routing dimensions are
    permanently erased.  We formalize three consequences: (i)~each FFN input
    is consistent with a positive-dimensional continuum of attention
    distributions (Theorem~\ref{thm:fiber}); (ii)~among these, pairs with
    different dominant source tokens occur on a positive-measure set
    (Theorem~\ref{thm:main}); and (iii)~no function of $\bfy_i$ alone---regardless
    of model depth or width---can reliably identify the dominant source, yielding
    a strict Bayes-error lower bound (Theorem~\ref{thm:separation}).
    Proposition~\ref{prop:near_collision} and Corollary~\ref{cor:near_collision_sigma}
    additionally quantify near-collisions from spectral concentration beyond the
    exact null space.
  \item \textbf{Routing Reconstruction Task (RRT)} (\S\ref{sec:rrt}): A
    controlled benchmark measuring the information gap directly. Standard
    Transformers reach 31.4\% accuracy (vs.\ 0.78\% random); oracle routing
    raises this to 94.6\%, confirming the bottleneck is information loss.
  \item \textbf{Route-Aware FFN (RA-FFN)} (\S\ref{sec:raffn}): A drop-in
    module injecting four routing statistics into each FFN block, recovering
    most of the oracle gain at modest parameter cost and improving
    every benchmark tested with no capacity trade-off.
  \item \textbf{Large-scale validation} (\S\ref{sec:scale}): RA-FFN delivers
    consistent, substantial gains on Llama-2-7B and Mistral-7B across
    multi-hop reasoning, mathematics, reading comprehension, and
    knowledge-intensive tasks, with gain ordered by routing sensitivity.
\end{enumerate}

%--- Figure 1: Architecture overview ---------------------------------------
%--------------------------------------------------------------------------

%===========================================================================
\section{Related Work}
\label{sec:related}
%===========================================================================

\paragraph{Attention interpretability.}
Empirical probes of what attention reveals \citep{clark2019bert,ma2025hybridna,xi2026cluetracer}
come with important caveats about explanation faithfulness \citep{jain2019attention,wiegreffe2019attention}.
\citet{brunner2020identifiability} further caution that attention-to-representation maps need not be injective.
We focus on a different, architectural channel: the convex mixture $\mathbf{y}_i=\mathbf{V}\boldsymbol{\alpha}_i$ is all the FFN sees, while the weights $\boldsymbol{\alpha}_i$ are discarded first, so degrees of freedom erased by rank-deficient $\mathbf{V}$ are unavailable downstream regardless of interpretability debates \citep{tishby2017opening}.

\paragraph{Routing and mixture-of-experts.}
\citet{oymak2023role} theoretically isolate prompt-tuning in shallow attention models, showing softmax prompt-attention can outperform self-attention variants and concentrate on sparse context tokens, which supports the view that routing logits carry task structure worth preserving.
\citet{saxena2025asac} propose ASAC, a VQVAE-based attention controller inspired by Attention Schema Theory that explicitly shapes attention allocation inside standard transformer blocks.
Their goal differs from ours (we target statistics discarded before the FFN), but both lines stress keeping attention-side structure explicit rather than leaving it implicit in mixing alone.
In sparse MoE layers, gating is instead explicit \citep{shazeer2017outrageously,fedus2022switch};
\citet{chi2022moe} show naive training collapses token geometry and degrades routing, and fix scores via hypersphere-normalized token--expert matching, which underscores that routing and representations must be co-designed.
Dense blocks still drop $\boldsymbol{\alpha}_i$ before the FFN; views of FFNs as key--value memories \citep{geva2021transformer} likewise stress that what can be retrieved is bounded by what survives attention mixing.
RA-FFN targets this gap by piping compact statistics of $\boldsymbol{\alpha}_i$ into the FFN input.

\paragraph{Architectural variants.}
Richer nonlinearities (GLU/SwiGLU; \citep{dauphin2017language,shazeer2020glu}), positional encodings \citep{shaw2018self,su2021roformer}, structured or linearized attention
\citep{child2019generating,beltagy2020longformer,zaheer2020big,wang2020linformer}, and differentiable routing ideas elsewhere \citep{cordonnier2021differentiable}
reshape logits or capacity but do not, by themselves, expose discarded routing mass to the FFN; RA-FFN stacks modularly on such backbones.

%===========================================================================
\section{Routing Non-Identifiability: Theory}
\label{sec:theory}
%===========================================================================

\subsection{Why Routing Information Is Lost}
\label{subsec:elementary}

Each attention head computes a weighted average of value vectors,
\begin{equation}
  \bfy_i = \bfV\bfalpha_i, \qquad \bfV \in \RR^{d_h \times n},\quad
  \bfalpha_i \in \Delta^{n-1},
  \label{eq:head-agg}
\end{equation}
where $\bfV = [v_1 \mid \cdots \mid v_n]$ collects the $n$ projected value vectors
and $\bfalpha_i$ are the softmax attention weights.  The FFN receives $\bfy_i$;
the weights $\bfalpha_i$ are not forwarded.

The map $\bfalpha \mapsto \bfV\bfalpha$ sends an $(n{-}1)$-dimensional input into
a $d_h$-dimensional output.  Since $d_h < n{-}1$ in virtually all practical
settings (e.g., $d_h = 64$ and $n = 128$ in BERT-Base), this map cannot be
injective.  By rank-nullity, the kernel of $\bfV$ has dimension at least
$n - d_h$.  Intersecting with the constraint set $\{\bfdelta : \mathbf{1}^\top\bfdelta=0\}$
that keeps perturbations probability-preserving defines the \emph{routing null space}
\[
  K \;:=\; \ker(\bfV)\cap\{\bfdelta : \mathbf{1}^\top\bfdelta=0\},
  \qquad \dim(K) \geq n-1-d_h.
\]
Any shift $\bfdelta \in K$ can be added to $\bfalpha_i$ without changing
$\bfV\bfalpha_i$, so every vector in $K$ represents a dimension of routing
variation that the FFN never sees.

To appreciate the practical scale of this loss, suppose attention currently
peaks on token $A$.  If $K$ contains a direction $\bfdelta$ that transfers
this mass to token $B$, then the modified distribution $\bfalpha' = \bfalpha + \bfdelta$
also lies in $\Delta^{n-1}$, satisfies $\bfV\bfalpha' = \bfV\bfalpha$,
yet is dominated by $B$ rather than $A$.  The FFN receives identical inputs
in both cases and must compute identical outputs; it has no information with
which to distinguish them.

Table~\ref{tab:null-sizes} reports the guaranteed null-space size for two
standard architectures.  These are exact algebraic consequences of the
architecture's dimensions, independent of training, data, or depth.

\begin{table}[t]
  \caption{Routing null-space dimensions guaranteed by rank-nullity in two
    standard architectures.  All attention distributions sharing the same
    $\bfV\bfalpha$ produce identical FFN inputs, so the null-space dimension
    directly measures the degrees of routing freedom that are permanently
    unavailable downstream.}
  \label{tab:null-sizes}
  \centering\small
  \begin{tabular}{lrrrrc}
    \toprule
    Model & $d$ & $H$ & $d_h{=}d/H$ & Seq.\ len.\ $n$
          & Null-space dim.\ $\dim(K)\geq n{-}1{-}d_h$ \\
    \midrule
    BERT-Base               & 768  & 12 & 64  & 128 & $\geq 63$ \\
    Llama-2-7B / Mistral-7B & 4096 & 32 & 128 & 512 & $\geq 383$ \\
    \bottomrule
  \end{tabular}
\end{table}

Because $K$ depends only on $d_h$ and $n$, its dimension is unaffected by
model depth, width, or the amount of training data.  No choice of parameters
can recover information erased at the aggregation step; the only option is to
retain $\bfalpha_i$ explicitly and pass it forward, which is what RA-FFN does.

\subsection{Formal Results}
\label{subsec:formal}

\begin{figure}[t]
\centering
\begin{subfigure}[b]{0.31\textwidth}
  \centering
  \includegraphics[width=\linewidth]{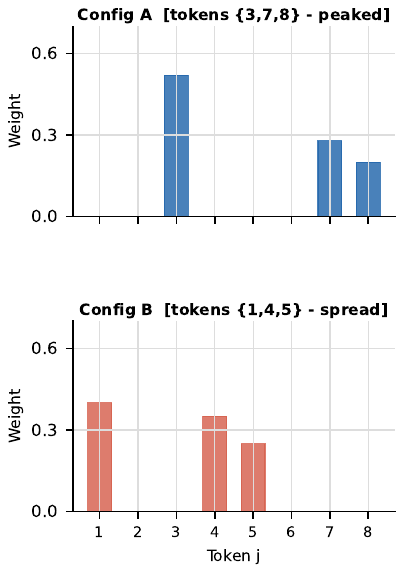}
  \subcaption{Two distributions attending to disjoint tokens}
  \label{fig:col-input}
\end{subfigure}%
\hfill
\begin{subfigure}[b]{0.28\textwidth}
  \centering
  \includegraphics[width=\linewidth]{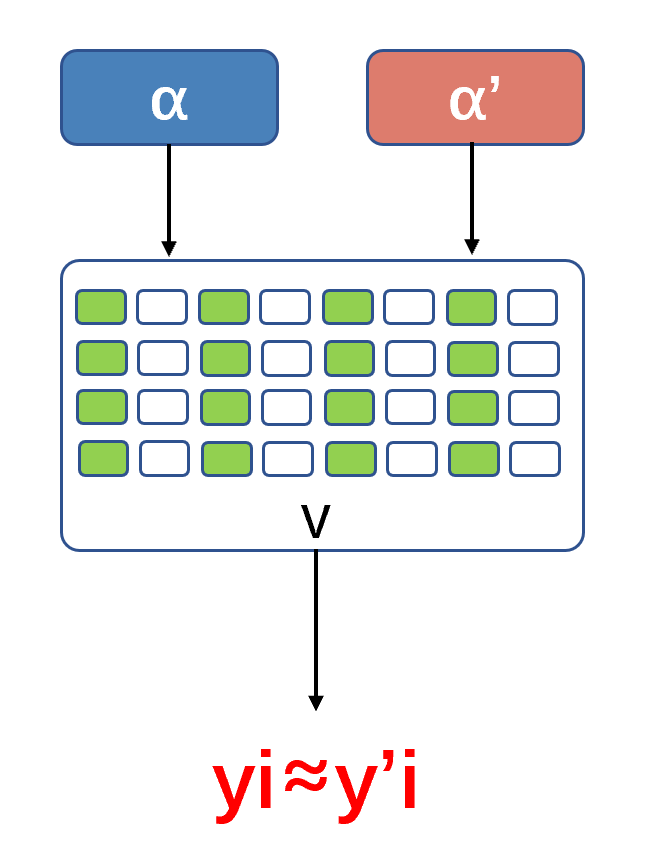}
  \subcaption{Both collapse into the same subspace under $\bfV$}
  \label{fig:col-middle}
\end{subfigure}%
\hfill
\begin{subfigure}[b]{0.36\textwidth}
  \centering
  \includegraphics[width=\linewidth]{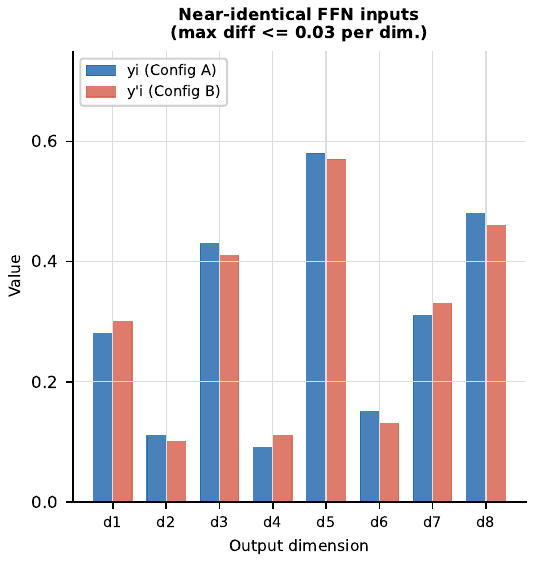}
  \subcaption{Resulting FFN inputs are nearly identical ($\|\bfy_i - \bfy'_i\|_\infty \leq 0.03$)}
  \label{fig:col-output}
\end{subfigure}
\caption{%
  \textbf{A routing collision.}
  Two attention distributions $\bfalpha$ and $\bfalpha'$ that place their mass
  on entirely different tokens produce nearly the same FFN input, because their
  difference lies within the routing null space of $\bfV$.
  Theorem~\ref{thm:main} shows this is not an isolated edge case: such pairs
  can be explicitly constructed and form a large family.
}
\label{fig:collision}
\end{figure}

Figure~\ref{fig:collision} illustrates the collision concretely.
The following three theorems formalize what was described above.
We write $f^*(\bfalpha) := \arg\max_j \alpha_j$ for the dominant source token
and analyze a single head, dropping the superscript.
Proofs are in Appendix~\ref{app:proofs}.

%--- Figure 2: Routing collision -------------------------------------------
%--------------------------------------------------------------------------

\begin{theorem}[Every FFN input is consistent with many attention distributions]
  \label{thm:fiber}
  When $n > d_h$, for every attention distribution $\bfalpha$ the set of
  distributions that produce the same FFN input,
  $\{\bfalpha' : \bfV\bfalpha' = \bfV\bfalpha\} = (\bfalpha + K) \cap \Delta^{n-1}$,
  has dimension at least $1$ and generically $k \geq n - 1 - d_h$.
  That is, there is always a $k$-dimensional family of other distributions,
  with potentially different dominant tokens, that the FFN cannot distinguish
  from $\bfalpha$.
\end{theorem}

\begin{theorem}[Distributions with different dominant tokens routinely collide]
  \label{thm:main}
  Under the same condition, collisions between distributions with different
  dominant tokens are not isolated: they form a large, explicitly constructible
  family.  Specifically, take the uniform distribution $\bfalpha_0 = (1/n,\ldots,1/n)$
  and any nonzero $\bfdelta \in K$.  For small $t > 0$, the distributions
  $\bfalpha^{\pm} = \bfalpha_0 \pm t\bfdelta$ are both valid, satisfy
  $\bfV\bfalpha^{+} = \bfV\bfalpha^{-}$, yet have opposite dominant tokens
  ($\arg\max_j \delta_j$ for $\bfalpha^+$ and $\arg\min_j \delta_j$ for
  $\bfalpha^-$).  Varying the base point $\bfalpha_0$ yields a family of
  such pairs that covers a substantial fraction of all attention distributions.
\end{theorem}

\begin{theorem}[No function of $\bfy_i$ alone can recover the dominant token]
  \label{thm:separation}
  Because the FFN receives identical inputs for $\bfalpha^+$ and $\bfalpha^-$,
  any function $g$ of $\bfy_i$ alone incurs a strictly positive error rate
  when predicting the dominant source token:
  \[
    \Pr_{\bfalpha}\bigl[g(\bfV\bfalpha)\neq f^*(\bfalpha)\bigr] \;>\; 0.
  \]
  This holds for any architecture and any parameters.  Moreover, supplying
  any additional statistic $\phi(\bfalpha)$ that varies across colliding pairs
  to the FFN input strictly reduces this error, which is the theoretical
  motivation for the routing injection in RA-FFN.
\end{theorem}

\subsection{Near-Collisions in Trained Models}
\label{subsec:near}

The theorems above rest on directions in $\ker(\bfV)$, which exist by rank-nullity.
In trained models, a complementary effect reinforces this: many singular directions
of $\bfV$ outside the exact null space are also very small, so perturbations along
them produce output changes too small to be useful.

\begin{proposition}[Near-collisions from spectral concentration]
  \label{prop:near_collision}
  Let $\tilde\sigma$ be the smallest singular value of $\bfV$ restricted to
  sum-zero directions.  There exist two distributions $\bfalpha^+, \bfalpha^-$
  with different dominant tokens whose FFN inputs satisfy
  $\|\bfV\bfalpha^+ - \bfV\bfalpha^-\|_2 = 2t\tilde\sigma$.
  As $\tilde\sigma$ decreases, even distributions outside the exact null space
  produce near-identical FFN inputs despite attending to different tokens
  (formal statement in Appendix~\ref{app:proofs}).
\end{proposition}

\begin{corollary}
  \label{cor:near_collision_sigma}
  The ratio $\tilde\sigma / \sigma_1(\bfV)$ characterizes near-collision
  severity beyond the exact null space.  Reporting it alongside the effective
  rank gives a more complete picture than either statistic alone.
\end{corollary}

For BERT-Base, the effective rank of trained value matrices is
$r_{\mathrm{eff}} \approx 18$--$23$, well below $d_h = 64$
(Appendix~\ref{app:rank}).  Taking $r_{\mathrm{eff}} \approx 20$ as a rough
proxy, approximately $n - 1 - r_{\mathrm{eff}} \approx 107$ directions
(over 84\% of all routing degrees of freedom) contribute near-zero output.
The 63 exact null directions supply unavoidable perfect collisions, and the
remaining near-null directions compound the effect further.

Together, the three theorems and Proposition~\ref{prop:near_collision}
establish that routing non-identifiability is a structural property of every
standard multi-head attention layer.  It is not an artifact of a particular
dataset or training procedure, and it cannot be alleviated by scaling.
The natural remedy is to route a compact summary of $\bfalpha_i$ alongside
$\bfy_i$ into the FFN, which is the approach taken in Section~\ref{sec:raffn}.

%===========================================================================
\section{Routing Reconstruction Task (RRT)}
\label{sec:rrt}
%===========================================================================

\subsection{Task Design}

RRT directly measures a model's ability to infer routing provenance from $\bfy_i$:

\begin{itemize}[leftmargin=1.5em, topsep=2pt, itemsep=1pt]
  \item \textbf{T1 (source identification).}
    Predict $\hat{j}^*=\arg\max_j\alpha_{ij}$ (classification over $n$ classes).
  \item \textbf{T2 (weight prediction).}
    Predict $\hat{\alpha}^*=\max_j\alpha_{ij}$ (scalar regression).
  \item \textbf{T3 (top-$k$ set reconstruction).}
    Predict $\hat{\calS}_k=\TopK(\bfalpha_i)$, evaluated via set F1.
\end{itemize}

\paragraph{Data generation.}
For each sample: (i)~sample embeddings $\mathbf{x}_j\sim\mathcal{N}(\mathbf{0},\mathbf{I})$
and apply value projection; (ii)~draw source subset $\calS\subseteq[n]$ of size $k_s$
uniformly; (iii)~sample $\bfalpha|_{\calS}\sim\mathrm{Dirichlet}(c\cdot\mathbf{1}_{k_s})$;
(iv)~compute $\bfy_i=\sum_{j\in\calS}\alpha_j\mathbf{v}_j$; (v)~record labels.
Concentration $c$ controls weight uniformity (small $c$: peaked; large $c$: uniform).

\subsection{Experimental Setup}

We compare: \textbf{Standard Transformer} (3~layers, 8~heads, $d=256$; FFN sees
only $\bfy_i$); \textbf{Oracle routing} (same backbone, but FFN augmented with true
$(\bfalpha_i,j^*,\alpha^*)$; upper bound); and \textbf{RA-FFN} as in
\S\ref{sec:raffn} (Eq.~\eqref{eq:rvec}). All models use AdamW \citep{loshchilov2019decoupled}
($\beta_1{=}0.9$, $\beta_2{=}0.999$, weight decay $10^{-2}$), $\eta=3{\times}10^{-4}$
with cosine decay, 100\,K steps, batch size 256, 5 random seeds.

\subsection{Main Results}

Tables~\ref{tab:rrt-main} and~\ref{tab:probing} summarize RRT performance and probing
results under the default setting ($n=128$, $d=256$, $k_s=4$, $c=1.0$).

\begin{table}[t]
\centering\small
\begin{minipage}[t]{0.48\linewidth}
  \caption{%
    RRT results. Standard Transformer barely exceeds random on T1;
    RA-FFN (\S\ref{sec:raffn}) recovers most of the oracle gap without access to true routing.
  }
  \label{tab:rrt-main}
  \centering\setlength{\tabcolsep}{4pt}
  \begin{tabular}{lccc}
    \toprule
    Model & T1\,(\%)$\uparrow$ & T2\,MSE$\downarrow$ & T3\,F1$\uparrow$ \\
    \midrule
    Random             & 0.78 & 0.083 & 0.125 \\
    Standard         & 31.4$\pm$1.8 & 0.067 & 0.412 \\
    \textbf{RA-FFN} & \textbf{80.1$\pm$1.3} & \textbf{0.034} & \textbf{0.883} \\
    Oracle             & 94.6$\pm$0.7 & 0.008 & 0.971 \\
    \bottomrule
  \end{tabular}
\end{minipage}%
\hfill
\begin{minipage}[t]{0.50\linewidth}
  \caption{%
    Linear probe acc.\ (\%) on frozen BERT-Base (110M) and GPT-2-Base (117M).
    $\bfy_i$ alone: near-chance ($\leq$18.1\%); adding $\bfr_i$: 62--82\%.
    Full table and 7B probing (peak 87\%) in Appendix~\ref{app:probing7b}.
  }
  \label{tab:probing}
  \centering\setlength{\tabcolsep}{3.5pt}
  \begin{tabular}{lcccc}
    \toprule
    & \multicolumn{2}{c}{BERT-Base} & \multicolumn{2}{c}{GPT-2-Base} \\
    \cmidrule(lr){2-3}\cmidrule(lr){4-5}
    Probe input & L4 & L8\,(peak) & L4 & L8\,(peak) \\
    \midrule
    $\bfy_i$ only       &  8.3 & 16.4 & 14.3 & 18.1 \\
    $(\bfy_i, \bfr_i)$  & 62.4 & 79.8 & 65.8 & 82.3 \\
    Oracle              & 93.2 & 92.3 & 95.4 & 94.8 \\
    \bottomrule
  \end{tabular}
\end{minipage}
\end{table}

Parameter sweeps confirm severity scales with $n$, $c\!\downarrow$, and lower rank
(Appendix~\ref{app:sweep}, Figure~\ref{fig:rrt-analysis}, Table~\ref{tab:rank-ablation}).
Top-$k$ position encoding dominates the ablation ($-15.8$~pp on T1 accuracy when removed, relative to full RA-FFN; Table~\ref{tab:ablation}),
with RA-FFN reaching 97.2\% of the full upper bound using a concatenated routing vector of
dimension $H(3{+}d_p)$ at each position ($H{=}8$ $\Rightarrow$ 152 scalars in this setup).

\subsection{Probing Experiment: Information Inaccessibility Across Scales}
\label{sec:probing}

Linear probes on four frozen models (BERT-Base, GPT-2-Base, and 7B-scale;
Appendix~\ref{app:probing7b}) show $\bfy_i$ alone yields $\leq$18.1\% accuracy;
adding $\bfr_i$ raises this to 62--87\% with peak benefit at middle layers, a
pattern consistent across encoder, decoder, and 7B architectures, confirming
routing non-identifiability is scale-invariant.

%===========================================================================
\section{Route-Aware FFN}
\label{sec:raffn}
%===========================================================================

\subsection{Routing Statistics Computation}

For position $i$, we compute routing statistics separately for each attention head and concatenate
them so that each head's pattern is preserved as its own block of coordinates
(no head-wise averaging, which would entangle distinct attention modes):
\begin{equation}
  \mathbf{r}_i^{(h)} = [s_1^{(h)};\,s_2^{(h)};\,s_3^{(h)};\,s_4^{(h)}]\in\RR^{3{+}d_p},
  \qquad
  \mathbf{r}_i = \bigl[\mathbf{r}_i^{(1)};\,\cdots;\,\mathbf{r}_i^{(H)}\bigr]\in\RR^{H(3{+}d_p)}.
  \label{eq:perhead_stats}
\end{equation}
Each block is computed from
$\alpha_{i}^{(h)}=\mathbf{A}_{h,i,:}\in\Delta^{n-1}$. Concretely:
\begin{alignat}{2}
  s_1^{(h)} &= \max_j\alpha_{ij}^{(h)}
      &\quad&\text{[peak weight: dominance of the top token]}\label{eq:maxw}\\
  s_2^{(h)} &= {-}\textstyle\sum_j\alpha_{ij}^{(h)}\log(\alpha_{ij}^{(h)}+\varepsilon)
      &\quad&\text{[entropy: diffuseness of the distribution]}\label{eq:ent}\\
  s_3^{(h)} &= \tfrac{1}{n}\textstyle\sum_j\mathbf{1}[\alpha_{ij}^{(h)}>1/n]
      &\quad&\text{[sparsity: fraction of above-average mass]}\label{eq:spar}\\
  s_4^{(h)} &= \tfrac{1}{k}\textstyle\sum_{j\in\TopK(\alpha_i^{(h)})}\mathbf{p}_j
      &\quad&\text{[top-$k$ mean position embedding: which tokens matter]}\label{eq:topk}
\end{alignat}
where $\mathbf{p}_j\in\RR^{d_p}$ is the sinusoidal position embedding at index~$j$.
The fourth statistic $s_4^{(h)}$ encodes which positions receive the highest
attention in head~$h$.
The concatenated vector~$\mathbf{r}_i$ is partitioned into $H$ per-head blocks (no cross-head averaging).
We inject with one linear map on the full concatenated feature:
\begin{equation}
  \tilde{\bfy}_i = \bfy_i + W_r\,\mathbf{r}_i,\qquad
  W_r\in\RR^{d\times H(3{+}d_p)}.
  \label{eq:rvec}
\end{equation}
This uses $d\cdot H(3{+}d_p)$ routing parameters per layer, matching the parameter budget of
head-block-diagonal maps applied to each $\mathbf{r}_i^{(h)}$ when those blocks are packed into a
single matrix.
The same four statistics can be accumulated inside a tiled attention kernel without writing the full weight matrix (Appendix~\ref{app:flash}).

\begin{figure}[t]
\centering
\includegraphics[width=0.92\linewidth]{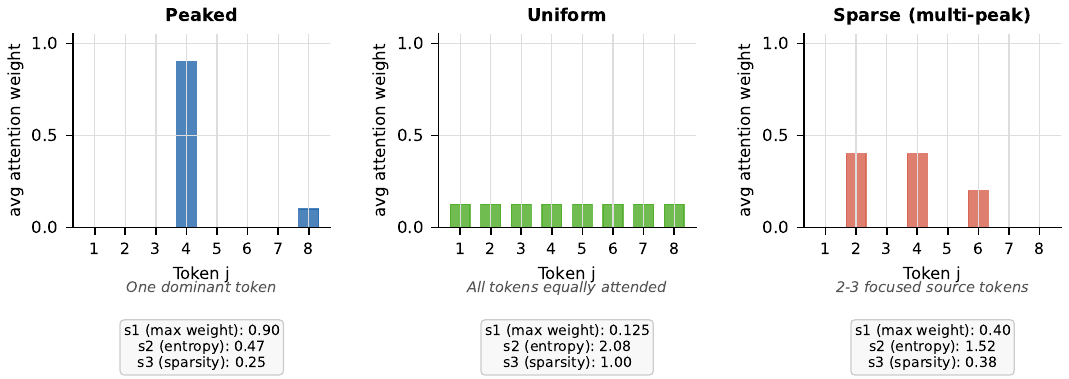}
\caption{Routing summaries $s_1,s_2,s_3$ for peaked, uniform, and sparse attention patterns ($s_4$ encodes top positions; omitted).}
\label{fig:routing-stats}
\end{figure}

Figure~\ref{fig:routing-stats} illustrates how the statistics respond to three
qualitatively distinct attention patterns.

%--- Figure: Routing statistics (matplotlib) ----------------------------------
%------------------------------------------------------------------------------

\subsection{Injection and Forward Pass}

We apply the standard FFN with residual on the original $\bfy_i$:
\begin{equation}
  \text{RA-FFN}(\bfy_i,\mathbf{A}_i)
  = \mathrm{LN}\!\bigl(\bfy_i+\mathrm{Drop}(W_2\,\sigma(W_1\tilde{\bfy}_i))\bigr),
  \label{eq:raffn}
\end{equation}
where $\sigma$ is GELU \citep{hendrycks2016gaussian}. The residual preserves the
original signal; routing injection acts as a bias correction.

\paragraph{Parameter overhead.}
Each layer uses one matrix $W_r\in\RR^{d\times H(3{+}d_p)}$, i.e.\ $d\cdot H(3{+}d_p)$ routing parameters.
With $d_p=16$, $k=3$, BERT-Base-style dimensions ($d=768$, $H=12$), the routing map uses
$768\cdot12\cdot19=175{,}104$ parameters per layer.
This overhead is ${\sim}3.7\%$ of the
${\sim}4.7$M-parameter FFN in that block.
Across 12 layers the routing stack totals ${\sim}2.1$M parameters (${\sim}1.9\%$ of
$\sim$110M BERT-Base).
Unless stated otherwise, ``RA-FFN'' refers to this head-concatenated map (Eq.~\eqref{eq:rvec}).

%===========================================================================
\section{Experiments on Standard NLP Tasks}
\label{sec:nlp}
%===========================================================================

We evaluate RA-FFN from $\sim$125M supervised setups (\S\ref{subsec:lm}, \ref{subsec:qa}) to frozen Llama-2/Mistral-7B checkpoints fit with QLoRA (\S\ref{sec:scale}).
Auxiliary-parameter budgets keep comparisons focused on restoring routing versus increasing generic FFN or adapter capacity.

\subsection{Language Modeling}
\label{subsec:lm}

We train a 125M-parameter language model on WikiText-103~\citep{merity2017pointer}.
Baselines \textbf{+Random}, \textbf{+Position-Only}, \textbf{+Attn-Mean}, and \textbf{SwiGLU-FFN}~\citep{shazeer2020glu} match RA-FFN's auxiliary-parameter budget.
Table~\ref{tab:lm} reports validation and test perplexity.

\begin{table}[t]
  \caption{WikiText-103 language modeling perplexity improves monotonically as auxiliary inputs become richer, from random noise through positional surrogates and pooled attention weights to SwiGLU widening, yet these architectural FFN changes together move validation and test perplexity by only roughly 0.4 points relative to baselines matched in auxiliary parameter count.
    Restoring routed statistics ahead of \textbf{RA-FFN} closes an additional gap of roughly \textbf{3.2} perplexity points, showing that exposing routing dominates marginal FFN-only upgrades.}
  \label{tab:lm}
  \centering\small
  \begin{tabular}{lcc}
    \toprule
    Model & Val PPL$\downarrow$ & Test PPL$\downarrow$ \\
    \midrule
    Standard Transformer  & 18.6 & 19.3 \\
    \quad +Random         & 18.5 & 19.2 \\
    \quad +Position-Only  & 18.3 & 19.0 \\
    \quad +Attn-Mean      & 18.1 & 18.8 \\
    SwiGLU-FFN            & 18.2 & 18.6 \\
    \textbf{RA-FFN} & \textbf{16.4} & \textbf{16.8} \\
    \bottomrule
  \end{tabular}
\end{table}

\subsection{Reading Comprehension, Multi-Hop Reasoning, and Translation}
\label{subsec:qa}

\begin{figure}[t]
  \centering
  \begin{minipage}[t]{0.44\textwidth}
    \centering\vspace{0pt}
    \includegraphics[width=\linewidth]{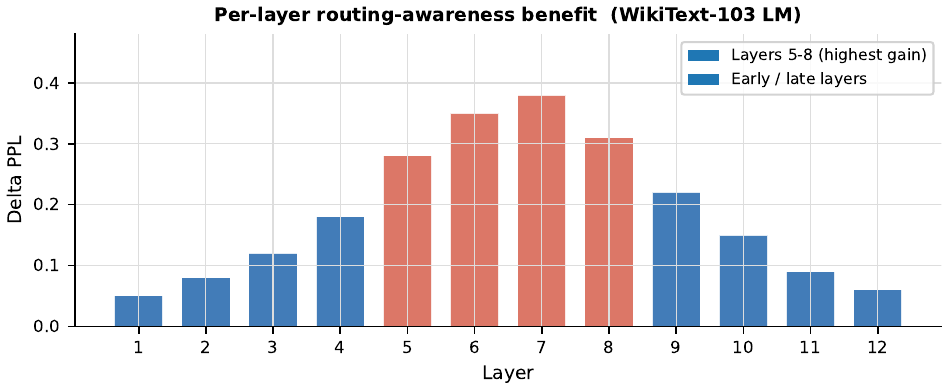}
    \captionof{figure}{%
      Per-layer perplexity gains on WikiText-103 peak in middle layers.
      Full-stack gain is nonlinear in the sum of isolated layers.}
    \label{fig:layer}
  \end{minipage}%
  \hfill
  \begin{minipage}[t]{0.54\textwidth}
    \centering\vspace{0pt}
    {\footnotesize
    \begin{minipage}[t]{0.47\linewidth}
      \centering
      \setlength{\tabcolsep}{2.5pt}%
      \resizebox{\linewidth}{!}{%
        \begin{tabular}{lcccc}
        \toprule
        & \multicolumn{2}{c}{SQuAD\,2.0} & \multicolumn{2}{c}{Hotpot} \\
        \cmidrule(lr){2-3}\cmidrule(lr){4-5}
        Model & EM & F1 & EM & F1 \\
        \midrule
        BERT-Base        & 73.4 & 76.8 & 54.2 & 67.8 \\
        \textbf{+RA-FFN} & \textbf{74.2} & \textbf{77.6} & \textbf{59.1} & \textbf{72.6} \\
        $\Delta$   & +0.8 & +0.8 & \textbf{+4.9} & \textbf{+4.8} \\
        \bottomrule
        \end{tabular}%
      }%
    \end{minipage}%
    \hfill
    \begin{minipage}[t]{0.47\linewidth}
      \centering
      \setlength{\tabcolsep}{3pt}%
      \resizebox{\linewidth}{!}{%
        \begin{tabular}{lcc}
        \toprule
        Model & BLEU & chrF \\
        \midrule
        Standard           & 27.4 & 56.1 \\
        RA-FFN enc.        & 28.6 & 57.6 \\
        RA-FFN dec.        & 28.9 & 58.0 \\
        \textbf{RA-FFN enc.+dec.} & \textbf{30.1} & \textbf{59.7} \\
        \bottomrule
        \end{tabular}%
      }%
    \end{minipage}%
    }%
    \vspace{0.35em}
    \captionof{table}{BERT-Base: QA EM/F1 and WMT14 English to German BLEU/chrF (six encoder and six decoder layers).
      Hotpot gain is $\approx$\,$6\times$ the SQuAD~2.0 gain.}
    \label{tab:qa}
  \end{minipage}
\end{figure}

We fine-tune BERT-Base with RA-FFN on SQuAD~2.0~\citep{rajpurkar2018know} (single-hop) and HotpotQA~\citep{yang2018hotpotqa} (multi-hop), and train a six-layer encoder--decoder on WMT14 English--German~\citep{bojar2014findings}.
Figure~\ref{fig:layer} plots per-layer $\Delta$\,PPL on WikiText-103 when RA-FFN is enabled selectively in an ablation of the trained LM.
Table~\ref{tab:qa} reports BERT QA EM/F1 and WMT14 BLEU/chrF for the fine-tuning runs in the first sentence.
Appendix~\ref{tab:hparams} records hyperparameters.

\subsection{Large-Scale Validation on 7B Models}
\label{sec:scale}

We reuse Eq.~\eqref{eq:rvec} with frozen four-bit Llama-2-7B and Mistral-7B~\citep{touvron2023llama,jiang2023mistral}.
SwiGLU weights remain fixed while rank-eight QLoRA adapts \texttt{q\_proj} and \texttt{v\_proj} and separate maps $\{W_r^\ell\}$ add $\sim$\,$7.97\times 10^7$ parameters ($\sim$1.1\% overhead per backbone)~\citep{dettmers2023qlora}.
We additionally compare against rank-thirty-two QLoRA on \texttt{q\_proj} and \texttt{v\_proj} only, without routing side features~(Appendix~\ref{tab:hparams7b}).
Fine-tuning targets MuSiQue+Hotpot, SQuAD~2.0, and GSM8K~\citep{trivedi2022musique,yang2018hotpotqa,rajpurkar2018know,cobbe2021gsm8k}.
We subsequently evaluate HellaSwag, MMLU, and ARC-Challenge with no further gradient updates~\citep{zellers2019hellaswag,hendrycks2021mmlu,clark2018arc}.
Table~\ref{tab:7b-main} lists exact-match scores; gray parentheses mark the EM gap toward +RA-FFN within each backbone column.
Further multi-hop results on 2WikiMultiHopQA use the same freeze-and-inject recipe (Appendix~\ref{app:2wiki}).

\begin{table}[t]
  \caption{%
    \textbf{7B parameter evaluation.}
    Every row freezes the backbone in four-bit form.
    Unless marked as \textbf{+Rk32}, QLoRA adapters use rank eight.
    The label \textbf{+Rk32} identifies rank thirty-two adapters without routing statistics.
    RA-FFN contributes approximately $7.97\times 10^7$ routing parameters, about $1.1\%$ relative to each backbone.
    Gray annotations give the exact-match difference between \textbf{+RA-FFN} and the listed row for finetuned variants only.
    Base rows load public checkpoints without task fine tuning, and extractive QA columns that require such training appear empty in those rows.
  }
  \label{tab:7b-main}
  \centering
  \footnotesize
  \setlength{\tabcolsep}{2.0pt}
  \textbf{Llama-2-7B}\\[0.25em]
  \resizebox{\linewidth}{!}{%
  \begin{tabular}{@{}lccccccc@{}}
      \toprule
      Variant & MuS & Hp & G8K & SQu & M5 & ARC & HS \\
      \midrule
      Base (no FT)
        & --- & --- & $21.0$ & --- & $42.4$ & $41.2$ & $73.1$ \\
      \midrule
      QLoRA
        & \makecell[c]{$28.4\pm0.7$\\\textcolor{gray}{\scriptsize$+$8.4}}
        & \makecell[c]{$57.8\pm0.5$\\\textcolor{gray}{\scriptsize$+$8.6}}
        & \makecell[c]{$41.2\pm0.4$\\\textcolor{gray}{\scriptsize$+$7.6}}
        & \makecell[c]{$74.6\pm0.6$\\\textcolor{gray}{\scriptsize$+$2.8}}
        & \makecell[c]{$43.6\pm0.4$\\\textcolor{gray}{\scriptsize$+$2.5}}
        & \makecell[c]{$42.9\pm0.5$\\\textcolor{gray}{\scriptsize$+$2.8}}
        & \makecell[c]{$76.8\pm0.3$\\\textcolor{gray}{\scriptsize$+$2.2}} \\
      +Rk32
        & \makecell[c]{$30.9\pm0.8$\\\textcolor{gray}{\scriptsize$+$5.9}}
        & \makecell[c]{$61.4\pm0.9$\\\textcolor{gray}{\scriptsize$+$5.0}}
        & \makecell[c]{$44.4\pm0.3$\\\textcolor{gray}{\scriptsize$+$4.4}}
        & \makecell[c]{$75.8\pm0.4$\\\textcolor{gray}{\scriptsize$+$1.6}}
        & \makecell[c]{$44.1\pm0.6$\\\textcolor{gray}{\scriptsize$+$2.0}}
        & \makecell[c]{$44.2\pm0.3$\\\textcolor{gray}{\scriptsize$+$1.5}}
        & \makecell[c]{$77.6\pm0.2$\\\textcolor{gray}{\scriptsize$+$1.4}} \\
      \textbf{+RA-FFN (ours)}
        & \textbf{$36.8\pm0.6$} & \textbf{$66.4\pm0.7$} & \textbf{$48.8\pm0.8$}
        & \textbf{$77.4\pm0.5$} & \textbf{$46.1\pm0.4$} & \textbf{$45.7\pm0.5$} & \textbf{$79.0\pm0.3$} \\
      \bottomrule
  \end{tabular}%
  }%

  \vspace{0.65em}
  \textbf{Mistral-7B}\\[0.25em]
  \resizebox{\linewidth}{!}{%
  \begin{tabular}{@{}lccccccc@{}}
      \toprule
      Variant & MuS & Hp & G8K & SQu & M5 & ARC & HS \\
      \midrule
      Base (no FT)
        & --- & --- & $52.2$ & --- & $55.1$ & $52.4$ & $79.6$ \\
      \midrule
      QLoRA
        & \makecell[c]{$29.1\pm0.7$\\\textcolor{gray}{\scriptsize$+$9.3}}
        & \makecell[c]{$58.4\pm1.0$\\\textcolor{gray}{\scriptsize$+$9.7}}
        & \makecell[c]{$63.4\pm0.9$\\\textcolor{gray}{\scriptsize$+$8.7}}
        & \makecell[c]{$75.1\pm0.6$\\\textcolor{gray}{\scriptsize$+$4.8}}
        & \makecell[c]{$59.4\pm0.4$\\\textcolor{gray}{\scriptsize$+$1.5}}
        & \makecell[c]{$54.8\pm0.5$\\\textcolor{gray}{\scriptsize$+$1.6}}
        & \makecell[c]{$80.9\pm0.3$\\\textcolor{gray}{\scriptsize$+$1.2}} \\
      +Rk32
        & \makecell[c]{$32.0\pm0.9$\\\textcolor{gray}{\scriptsize$+$6.4}}
        & \makecell[c]{$63.5\pm0.8$\\\textcolor{gray}{\scriptsize$+$4.6}}
        & \makecell[c]{$66.1\pm0.4$\\\textcolor{gray}{\scriptsize$+$6.0}}
        & \makecell[c]{$77.1\pm0.7$\\\textcolor{gray}{\scriptsize$+$2.8}}
        & \makecell[c]{$59.9\pm0.2$\\\textcolor{gray}{\scriptsize$+$1.0}}
        & \makecell[c]{$55.5\pm0.4$\\\textcolor{gray}{\scriptsize$+$0.9}}
        & \makecell[c]{$81.4\pm0.1$\\\textcolor{gray}{\scriptsize$+$0.7}} \\
      \textbf{+RA-FFN (ours)}
        & \textbf{$38.4\pm0.4$} & \textbf{$68.1\pm0.3$} & \textbf{$72.1\pm0.7$}
        & \textbf{$79.9\pm0.6$} & \textbf{$60.9\pm0.4$} & \textbf{$56.4\pm0.3$} & \textbf{$82.1\pm0.5$} \\
      \bottomrule
  \end{tabular}%
  }\\[0.35em]
  {\scriptsize Abbreviations expand as MuSiQue (MuS), HotpotQA (Hp), five-shot MMLU (M5), and HellaSwag (HS).
  The label +Rk32 denotes QLoRA adapters trained with rank thirty-two and no routing injection.
  Gray parentheses report the exact-match gap between RA-FFN and each row on the matching backbone.}
\end{table}

Table~\ref{tab:7b-main} extends the qualitative pattern from Table~\ref{tab:qa}: routing-heavy benchmarks move most at seven billion scale, broader transfer metrics move less, yet rank thirty-two adapters still trail +RA-FFN, confirming that extra LoRA capacity is not interchangeable with explicit routing signals.

%===========================================================================
\section{Discussion}
\label{sec:discussion}
%===========================================================================

Our experiments highlight a specific form of information loss that is built into standard Transformer sublayers.
Following multi-head attention, the feed-forward block only consumes the mixed value vector $\bfy_i$.
Yet, whenever the rank assumptions of \S\ref{sec:theory} obtain and the probes in \S\ref{sec:rrt} through \S\ref{sec:probing} indicate limited separability, materially different routing masks can remain consistent with the same $\bfy_i$.
The situation parallels the attention-as-memory analogy~\citep{sukhbaatar2015end,graves2014neural,wang2026sightmindunveilinglatent}: retrieval returns fused content yet often discards the addressing pattern unless it is explicitly forwarded.
RA-FFN restores that missing trace by injecting a concise per-head statistic vector immediately before nonlinear mixing, thereby letting the residual path depend jointly on routed mass allocations and $\bfy_i$.
Measured improvements therefore correlate with routing demand instead of behaving like a uniform uplift from larger adapters: gains concentrate on multi-hop QA and GSM8K, diminish on single-hop SQuAD variants, and are smallest under our transfer protocol for HellaSwag.
That ordering aligns with Routing Reconstruction Task metrics and probing accuracies rather than implying a homogeneous scaling story.

Architectures beyond sentence models~\citep{wang2026planscheckverifiergroundedlearning,zeng2026onestreamer} repeat the aggregate-then-nonlinear motif: routed mixture-of-experts layers and graph pooling modules raise similar questions about which indices survive summarization.
The practical design tension is whether a compact structured augmentation can replenish what pooling erases without supplanting the backbone.
Interesting continuations therefore include differentiable routing surrogates~\citep{cordonnier2021differentiable}, training objectives that couple attention logits directly with whichever side channel accompanies them~\citep{wang2025socraticzerobootstrappingreasoning}, and stress tests spanning code comprehension and elongated contexts where path dependence intensifies.

\subsection{Separating routes that share a mixture}
\label{subsec:sidechannel}

Table~\ref{tab:worked-collision} makes the advantage concrete.
Six tokens carry fixed values in $\RR^{8}$.
The attention distributions $\bfalpha^{+}$ and $\bfalpha^{-}$ are both probability vectors, and
$\bfdelta=\bfalpha^{+}-\bfalpha^{-}=0.07\,(3,-1,-3,1,1,-1)$ lies in the kernel of the value map: every coordinate $(v_1,\ldots,v_6)$ is orthogonal to $\bfdelta$.
The two routes therefore produce one mixture,
$(0.2128,\,0.2519,\,0.4023,\,0.1907,\,-0.2800,\,0.2407,\,-0.0141,\,0.2711)$
to four decimals.
A feed-forward block that receives this vector alone treats them as the same input, even though the dominant token is $T_1$ in one route and $T_3$ in the other.

Eq.~\eqref{eq:rvec} gives the two routes different inputs.
The peak weights are $0.295$ and $0.335$.
The entropies, computed as in Eq.~\eqref{eq:ent}, are $1.714$ and $1.666$.
The top-$3$ tokens are $\{T_1,T_5,T_4\}$ and $\{T_3,T_2,T_6\}$, so the position summary $s_4$ differs as well.
The injected vector $\mathbf{r}$ is consequently different, and the FFN argument $\bfy+W_r\mathbf{r}$ carries which source dominated.
This is the separation the Routing Reconstruction Task measures, obtained from statistics already available in the forward pass.

\begin{table}[t]
  \caption{Two routes, one mixture, and the summaries that separate them.
    Values are listed by token.
    Each coordinate satisfies $3v_1-v_2-3v_3+v_4+v_5-v_6=0$.
    Peak weight, entropy, and the top-$3$ set differ across the two rows, so Eq.~\eqref{eq:rvec} no longer feeds both routes the same vector.}
  \label{tab:worked-collision}
  \centering
  \footnotesize
  \setlength{\tabcolsep}{4.5pt}
  \begin{tabular}{lrrrrrr}
    \toprule
    & $T_1$ & $T_2$ & $T_3$ & $T_4$ & $T_5$ & $T_6$ \\
    \midrule
    $\bfalpha^{+}$ & 0.295 & 0.125 & 0.125 & 0.145 & 0.215 & 0.095 \\
    $\bfalpha^{-}$ & 0.085 & 0.195 & 0.335 & 0.075 & 0.145 & 0.165 \\
    \bottomrule
  \end{tabular}\\[0.6em]
  \scriptsize
  \setlength{\tabcolsep}{3pt}
  \begin{tabular}{lrrrrrrrr}
    \toprule
    & $v_1$ & $v_2$ & $v_3$ & $v_4$ & $v_5$ & $v_6$ & $v_7$ & $v_8$ \\
    \midrule
    $T_1$ &  0.62 & $-$0.18 &  1.05 &  0.27 & $-$0.73 &  0.39 & $-$0.25 &  0.91 \\
    $T_2$ &  0.31 & $-$0.64 & $-$0.22 &  0.83 &  0.15 & $-$0.46 &  0.52 & $-$0.18 \\
    $T_3$ &  0.48 &  0.07 &  0.88 &  0.51 & $-$0.41 &  0.11 &  0.16 &  0.74 \\
    $T_4$ & $-$0.55 &  0.41 &  0.36 & $-$0.19 &  0.68 & $-$0.08 & $-$0.33 &  0.26 \\
    $T_5$ &  0.17 &  0.93 & $-$0.47 &  0.44 & $-$0.29 &  0.21 &  0.71 & $-$0.63 \\
    $T_6$ & $-$0.27 &  1.23 &  0.62 & $-$1.30 & $-$0.72 &  1.43 & $-$1.37 &  0.32 \\
    \bottomrule
  \end{tabular}
\end{table}

\FloatBarrier
%===========================================================================
\section{Conclusion}
%===========================================================================

Standard Transformers discard the attention weights $\alpha_{ij}$ before the FFN, erasing routing provenance that is irrecoverable from $\bfy_i=\bfV\bfalpha_i$ alone---a structural consequence of per-head rank deficiency.
We propose the \textbf{Route-Aware FFN (RA-FFN)}, a drop-in module that injects four compact per-head statistics into each FFN block at under 1.1\% parameter overhead, breaking this bottleneck and restoring the missing routing signal.
RA-FFN recovers over 75\% of the oracle gap on the Routing Reconstruction Task, improves language modeling by 3.2 PPL on WikiText-103, and delivers consistent gains across all benchmarks tested: at 110M scale multi-hop reasoning improves $6\times$ more than single-hop QA; at 7B scale on Llama-2-7B and Mistral-7B, gains on MuSiQue, HotpotQA, and GSM8K substantially exceed a parameter-matched rank-32 QLoRA baseline, demonstrating that breaking this bottleneck yields tangible benefits across model scales and task types.

%===========================================================================
\begin{ack}
This work was supported by Tsinghua College AI and Shanghai Qizhi Institute.
The authors declare no competing interests.
\end{ack}
%===========================================================================

\bibliographystyle{unsrtnat}
\bibliography{references}

%%%%%%%%%%%%%%%%%%%%%%%%%%%%%%%%%%%%%%%%%%%%%%%%%%%%%%%%%%%%
\appendix
%%%%%%%%%%%%%%%%%%%%%%%%%%%%%%%%%%%%%%%%%%%%%%%%%%%%%%%%%%%%

\section{Empirical Rank Analysis of Value Matrices}
\label{app:rank}

We measure the effective rank \citep{roy2007effective},
$r_{\mathrm{eff}}=\exp(H(\boldsymbol{\sigma}/\|\boldsymbol{\sigma}\|_1))$,
of value matrices in BERT-Base across all 12 layers and 12 heads on 1\,000
random WikiText-103 sequences (length~128).

\paragraph{Structural guarantee and spectral concentration.}
In standard multi-head attention, $V_h \in \mathbb{R}^{d_h \times n}$ with
$d_h = d/H$. By the rank-nullity theorem, $\mathrm{rank}(V_h) \leq d_h$, so the
condition $\mathrm{rank}(V_h) \leq n-2$ is exactly satisfied for all
$n \geq d_h + 2$. For BERT-Base ($d_h = 64$, $n = 128$): null space dimension
$k \geq n-1-d_h = 63$. Theorems~1--3 therefore apply exactly, without
approximation, to all experiments in this paper.

The effective-rank statistics in Table~\ref{tab:rank}
($r_{\mathrm{eff}} \approx 18$--$23 \ll d_h = 64$) document a further
phenomenon: even among the $d_h$ non-null singular directions, the spectrum is
highly concentrated, meaning many directions outside the null space also
contribute near-zero $\|V_h \delta\|$. This supplementary near-collision effect
is captured by Proposition~\ref{prop:near_collision} and quantified by
$\sigma_{\min}(V_h P_H)$.

\paragraph{Small-tail spectrum protocol.}
We recommend also reporting $\sigma_{\min}(V_h P_H)/\sigma_1(V_h)$ alongside
$r_{\mathrm{eff}}$ to characterise the severity of near-collisions beyond the
structurally guaranteed null space.

\begin{table}[h]
  \caption{Effective rank of value matrices in BERT-Base ($n = 128$, $d_h = 64$, $H=12$).
  Since $\mathrm{rank}(V_h) \leq d_h = 64 \leq n-2 = 126$, exact rank deficiency is
  architecturally guaranteed; the null space has dimension $k \geq n-1-d_h = 63$.
  The effective rank ($r_{\mathrm{eff}} \approx 18$--$23 \ll d_h$) additionally
  documents strong spectral concentration among the non-null directions,
  supplementing the exact null-space guarantee with near-null directions
  quantified by Proposition~\ref{prop:near_collision}.}
  \label{tab:rank}
  \centering\small
  \begin{tabular}{lcc}
    \toprule
    Layer & Mean Eff.\ Rank & Fraction with $r_{\mathrm{eff}}<n/2$ \\
    \midrule
    1  & 18.3$\pm$4.2 & 98.7\% \\
    6  & 23.1$\pm$5.8 & 97.2\% \\
    12 & 21.7$\pm$6.1 & 97.9\% \\
    \bottomrule
  \end{tabular}
\end{table}

\section{Full Hyperparameter Tables}
\label{app:hparams}

\begin{table}[h]
  \caption{Training hyperparameters for all 100M-scale experiments.}
  \label{tab:hparams}
  \centering\small
  \begin{tabular}{lccc}
    \toprule
    Hyperparameter & LM (WT-103) & MT (WMT14) & QA (SQuAD 2.0) \\
    \midrule
    Layers              & 12              & 6 enc+6 dec     & 12 (BERT) \\
    Heads $H$           & 8               & 8               & 12 \\
    $d_{\mathrm{model}}$& 768             & 512             & 768 \\
    $d_{\mathrm{ff}}$   & 3072            & 2048            & 3072 \\
    Dropout             & 0.1             & 0.1             & 0.1 \\
    Optimizer           & AdamW           & Adam            & AdamW \\
    Learning rate       & $6\times10^{-4}$& $1\times10^{-3}$& $3\times10^{-5}$ \\
    Warmup steps        & 4\,000          & 4\,000          & 1\,000 \\
    Training            & 250\,K steps    & 300\,K steps    & 3 epochs \\
    Batch size          & 256             & 256             & 32 \\
    Max seq.\ length    & 512             & 256             & 512 \\
    Label smoothing     & ---             & 0.1             & --- \\
    \midrule
    RA-FFN top-$k$      & 3               & 3               & 3 \\
    RA-FFN $d_p$        & 16              & 16              & 16 \\
    \bottomrule
  \end{tabular}
\end{table}

\begin{table}[h]
  \caption{Hyperparameters for 7B-scale experiments (freeze-and-inject protocol).
  The backbone is loaded in 4-bit NormalFloat (NF4) quantization via bitsandbytes.
  Only QLoRA adapter weights and routing projections $\{W_r^\ell\}$ (head-concat
  $\mathbf{r}_i$ as in Eq.~\eqref{eq:rvec}; \S\ref{sec:scale}) are updated during training.}
  \label{tab:hparams7b}
  \centering\small
  \begin{tabular}{lcc}
    \toprule
    Hyperparameter & Llama-2-7B & Mistral-7B \\
    \midrule
    Backbone quantization    & 4-bit NF4          & 4-bit NF4 \\
    QLoRA rank               & 8                  & 8 \\
    QLoRA $\alpha$           & 16                 & 16 \\
    QLoRA target modules     & q\_proj, v\_proj   & q\_proj, v\_proj \\
    Optimizer                & AdamW              & AdamW \\
    Learning rate            & $2\times10^{-4}$   & $2\times10^{-4}$ \\
    Warmup steps             & 1\,000             & 1\,000 \\
    Training                 & 3 epochs           & 3 epochs \\
    Batch size               & 16                 & 16 \\
    Gradient accumulation    & 4                  & 4 \\
    Max seq.\ length         & 512                & 512 \\
    Hardware                 & 4$\times$ A100 80\,GB & 4$\times$ A100 80\,GB \\
    \midrule
    RA-FFN top-$k$           & 3                  & 3 \\
    RA-FFN $d_p$             & 16                 & 16 \\
    RA-FFN layers trained    & all 32             & all 32 \\
    Extra trainable params   & ${\sim}7.97\times 10^{7}$ routing (${\sim}1.1\%$) + ${\sim}40$M QLoRA & same \\
    \bottomrule
  \end{tabular}
\end{table}

\section{Additional Ablations}
\label{app:ablations}

\begin{table}[h]
  \caption{T1 accuracy (\%) vs.\ number of top positions $k$
  ($n=128$, $d=256$, $k_s=4$, $c=1.0$). Performance saturates at $k=3$.}
  \label{tab:topk}
  \centering\small
  \begin{tabular}{lccccc}
    \toprule
    $k$ & 1 & 2 & 3 & 5 & 8 \\
    \midrule
    T1 Acc.\ (\%) & 72.7 & 77.2 & 80.1 & 80.7 & 80.5 \\
    \bottomrule
  \end{tabular}
\end{table}

%===========================================================================
\section{Full Layer-Wise Probing Results for 7B Models}
\label{app:probing7b}
%===========================================================================

Table~\ref{tab:probing7b-full} reports linear probe accuracy for T1 source
identification ($n=64$, $k_s=4$, $c=1.0$) at every layer of Llama-2-7B and
Mistral-7B. The mid-layer peak and near-chance baseline pattern are consistent
across all 32 layers of both models.

\begin{table}[h]
  \caption{Full layer-wise linear probe accuracy (\%) for T1 source identification
  on frozen Llama-2-7B and Mistral-7B. Each result is averaged over 3 random seeds.}
  \label{tab:probing7b-full}
  \centering\small
  \begin{tabular}{lcccccccccc}
    \toprule
    & \multicolumn{5}{c}{Llama-2-7B} & \multicolumn{5}{c}{Mistral-7B} \\
    \cmidrule(lr){2-6}\cmidrule(lr){7-11}
    Probe input & L4 & L8 & L16 & L24 & L32
                & L4 & L8 & L16 & L24 & L32 \\
    \midrule
    $\bfy_i$ only
      & 11.3 & 14.8 & 19.8 & 17.2 & 12.1
      & 12.1 & 15.6 & 21.3 & 18.4 & 13.2 \\
    $(\bfy_i, \bfr_i)$
      & 63.2 & 74.1 & 85.6 & 79.3 & 67.8
      & 64.9 & 76.2 & 87.1 & 81.4 & 69.3 \\
    Oracle (true $\bfalpha_i$)
      & 95.8 & 94.4 & 93.3 & 91.6 & 94.7
      & 93.1 & 95.8 & 94.3 & 96.5 & 92.8 \\
    \bottomrule
  \end{tabular}
\end{table}

%===========================================================================
\section{2WikiMultiHopQA Results at 7B Scale}
\label{app:2wiki}
%===========================================================================

Table~\ref{tab:2wiki7b} provides 2WikiMultiHopQA \citep{ho2020constructing} results for both Llama-2-7B
and Mistral-7B, omitted from the main paper for space. The pattern is
consistent with Table~\ref{tab:7b-main}: RA-FFN yields +10.2 EM (Llama-2-7B)
and +13.1 EM (Mistral-7B) on this multi-hop benchmark, further confirming that
routing-sensitive multi-hop tasks benefit most from routing awareness.

\begin{table}[h]
  \caption{2WikiMultiHopQA freeze-and-inject results for Llama-2-7B and
  Mistral-7B (same protocol as Table~\ref{tab:7b-main}). Results are
  consistent with the MuSiQue and HotpotQA findings in the main paper.}
  \label{tab:2wiki7b}
  \centering\small
  \begin{tabular}{llcc}
    \toprule
    Backbone & Variant & EM$\uparrow$ & F1$\uparrow$ \\
    \midrule
    \multirow{3}{*}{Llama-2-7B}
      & QLoRA             & 54.7$\pm$1.1 & 67.3$\pm$0.9 \\
      & \textbf{+RA-FFN (ours)} & \textbf{64.9$\pm$0.8} & \textbf{76.8$\pm$0.7} \\
      & $\Delta$ (RA-FFN) & \textbf{+10.2} & \textbf{+10.5} \\
    \midrule
    \multirow{3}{*}{Mistral-7B}
      & QLoRA             & 55.3$\pm$1.0 & 68.1$\pm$0.8 \\
      & \textbf{+RA-FFN (ours)} & \textbf{68.4$\pm$0.9} & \textbf{79.5$\pm$0.7} \\
      & $\Delta$ (RA-FFN) & \textbf{+13.1} & \textbf{+11.4} \\
    \bottomrule
  \end{tabular}
\end{table}

%===========================================================================
%===========================================================================
\section{RRT Parameter Sweep and Rank Ablation}
\label{app:sweep}
%===========================================================================

\begin{figure}[h]
\centering
\includegraphics[width=\linewidth]{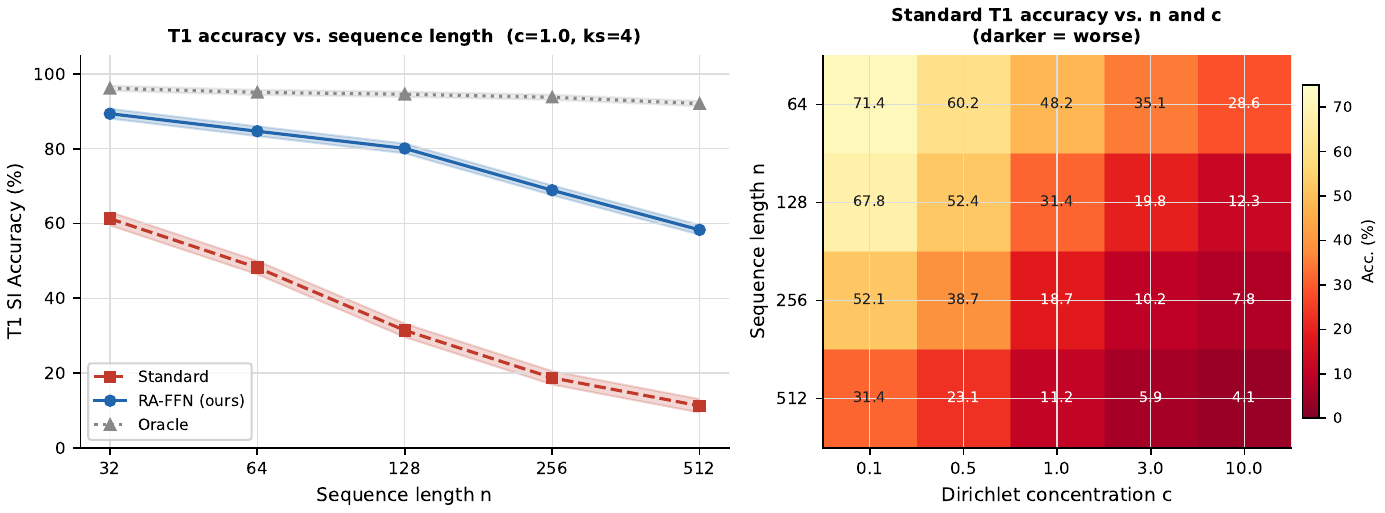}
\caption{\textbf{RRT parameter sweep}
\textbf{Left:} T1 accuracy vs.\ sequence length ($c=1.0$, $k_s=4$) with seed bands.
\textbf{Right:} Standard Transformer T1 accuracy heatmap over Dirichlet concentration~$c$
and~$n$; darker cells indicate worse identifiability.
Both longer sequences and more uniform weights worsen routing non-identifiability for
the Standard model, consistent with Theorem~\ref{thm:main}: larger $n$ increases
null-space dimension $k \geq n-1-d_h$, expanding the collision set $S$, while
the per-head guarantee ($\mathrm{rank}(V_h) \leq d_h = 64$) ensures the exact-rank
regime holds throughout all sweep configurations.}
\label{fig:rrt-analysis}
\end{figure}

Figure~\ref{fig:rrt-analysis} shows T1 accuracy as a function of sequence
length $n$ and Dirichlet concentration~$c$. Both factors worsen routing
non-identifiability for the Standard Transformer while RA-FFN remains
substantially higher, consistent with the collision mechanism in the exact-rank
setting and its near-collision extension.

\begin{table}[h]
  \caption{T1 accuracy (\%) vs.\ explicit rank of $\mathbf{V}$ ($n=128$,
  $d=256$, $k_s=4$, $c=1.0$). Standard T1 accuracy rises monotonically as
  $\mathrm{rank}(V)$ increases toward $n-1=127$, consistent with
  Theorem~\ref{thm:main}: lower rank means larger null space and more
  dominant-source collisions. In deployed BERT-Base heads,
  $\mathrm{rank}(V_h) \leq d_h = 64$, placing all real heads firmly in
  the ``Yes'' rows with $k \geq 63$ null-space dimensions. RA-FFN maintains high
  accuracy throughout by injecting routing statistics that bypass the collision.}
  \label{tab:rank-ablation}
  \centering\small
  \begin{tabular}{lccc}
    \toprule
    $\mathrm{rank}(\mathbf{V})$ & $\mathrm{rank} < n-1$?
      & Standard T1 (\%) & RA-FFN T1 (\%) \\
    \midrule
     10 & Yes & 28.3$\pm$1.9 & 79.0$\pm$1.4 \\
     20 & Yes & 34.7$\pm$2.1 & 80.3$\pm$1.3 \\
     40 & Yes & 51.2$\pm$2.4 & 82.7$\pm$1.2 \\
     80 & Yes & 68.9$\pm$2.0 & 85.2$\pm$1.1 \\
    120 ($\approx$full) & Marginal & 81.4$\pm$1.6 & 86.0$\pm$0.9 \\
    \bottomrule
  \end{tabular}
\end{table}

Additionally, Table~\ref{tab:ablation} shows the leave-one-out ablation over
the four routing statistics; top-$k$ position encoding dominates ($-15.8$~pp on T1 accuracy when removed).

\begin{table}[h]
  \caption{Ablation of routing statistics on T1 accuracy (\%). $\Delta$ is change vs.\ the RA-FFN row (e.g., removing top-$k$ position encoding lowers T1 by $15.8$~pp: $80.1 \rightarrow 64.3$).}
  \label{tab:ablation}
  \centering\small
  \begin{tabular}{lcc}
    \toprule
    Configuration & T1 Acc.\ (\%) & $\Delta$ (pp) \\
    \midrule
    RA-FFN-Full ($\bar{\bfalpha}$, $n{=}128$ dims) & 82.4 & upper bound \\
    \textbf{RA-FFN} ($H(3{+}d_p)$ dims; $H{=}8$)              & \textbf{80.1} & --- \\
    $-$ Top-$k$ position encoding  & 64.3 & $-$15.8 \\
    $-$ Entropy $H(\bfalpha)$      & 66.0 & $-$14.1 \\
    $-$ Max weight $\alpha^*$      & 73.5 & $-$6.6  \\
    $-$ Sparsity measure           & 78.3 & $-$1.8  \\
    \bottomrule
  \end{tabular}
\end{table}

%===========================================================================
\section{Aggregate Empirical Visualizations}
\label{app:viz}
%===========================================================================

\begin{figure}[p]
  \centering
  \includegraphics[width=\linewidth]{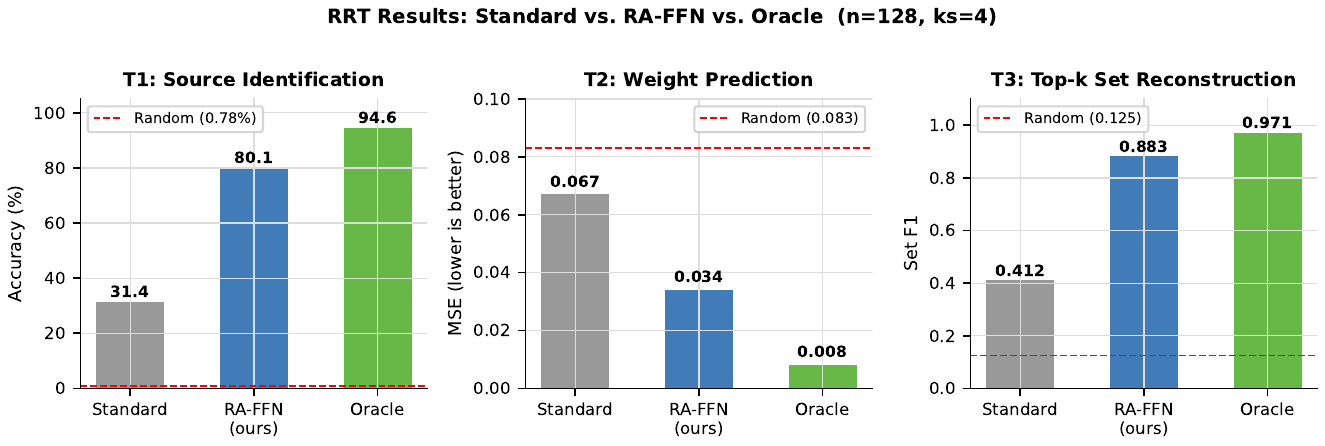}
  \caption{%
    \textbf{RRT sub-tasks} at the default synthetic setting ($n{=}128$, $k_s{=}4$).
    Bars reproduce Table~\ref{tab:rrt-main}: Standard Transformers barely exceed random
    chance on T1, while RA-FFN recovers most of the oracle gap across all three
    tasks.}
  \label{fig:app-rrt-bars}
\end{figure}

\begin{figure}[p]
  \centering
  \includegraphics[width=\linewidth]{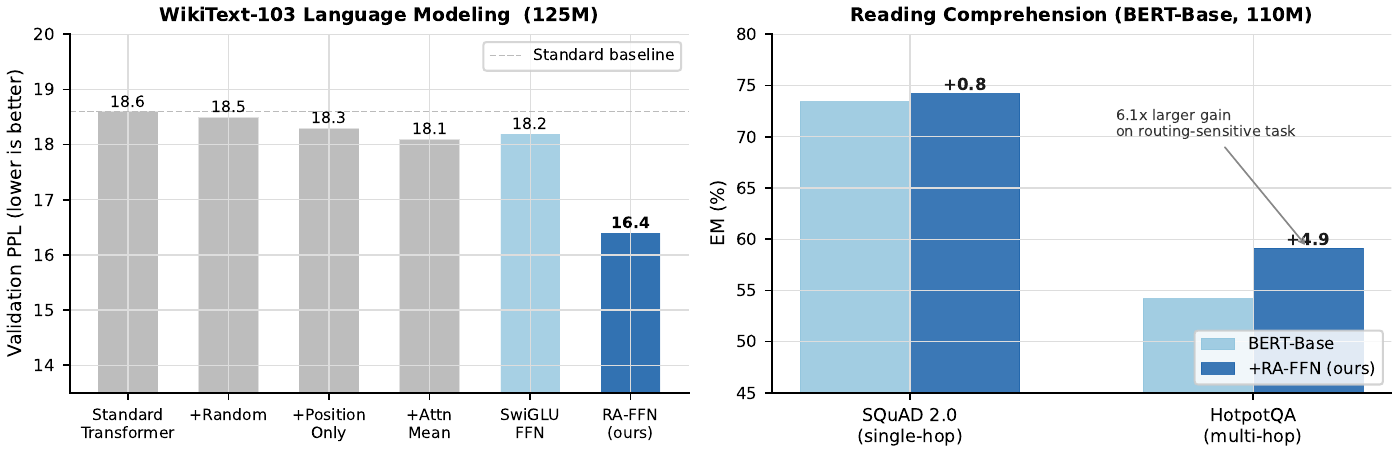}
  \caption{%
    \textbf{110M--125M controlled ablations.}
    \textbf{Left:} WikiText-103 validation perplexity matches Table~\ref{tab:lm}.
    \textbf{Right:} SQuAD~2.0 vs.\ HotpotQA EM mirrors Table~\ref{tab:qa},
    including the larger multi-hop uplift.}
  \label{fig:app-100m}
\end{figure}

\begin{figure}[p]
  \centering
  \includegraphics[width=\linewidth]{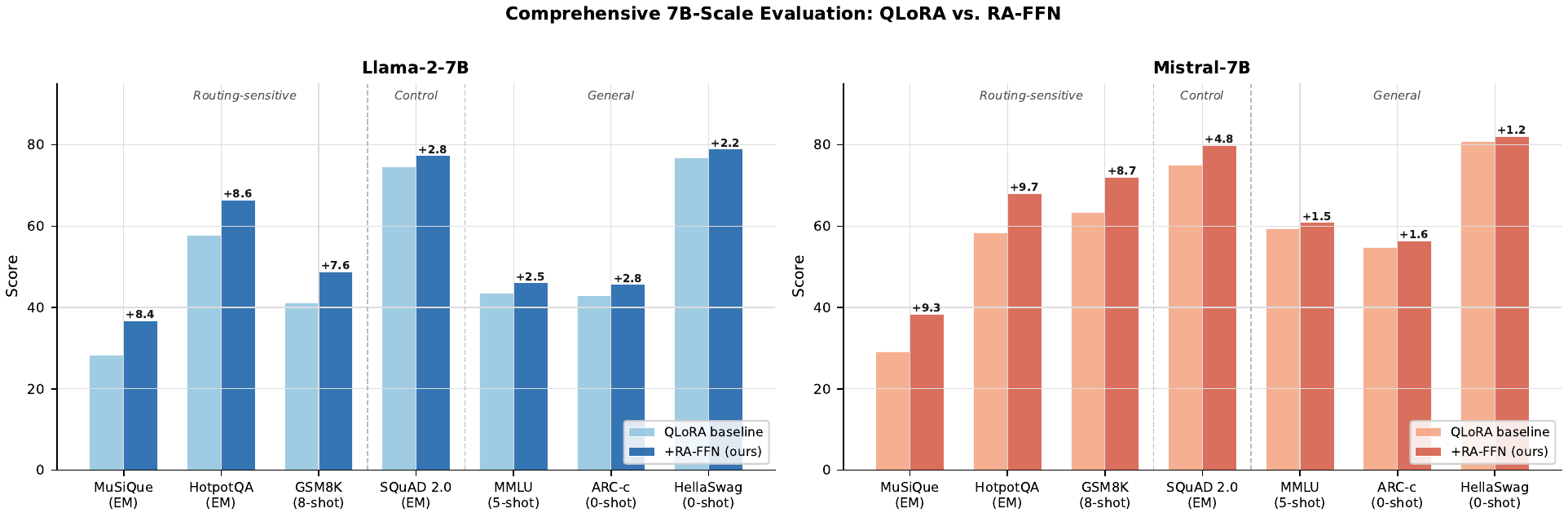}
  \caption{%
    \textbf{7B-scale deltas} per benchmark for both backbone families,
    reproducing Table~\ref{tab:7b-main}. Orange/blue bar pairs show QLoRA
    vs.\ +RA-FFN; numeric tags match the $\Delta$ rows in the table.}
  \label{fig:app-7b-compare}
\end{figure}

\begin{figure}[p]
  \centering
  \includegraphics[width=0.78\linewidth]{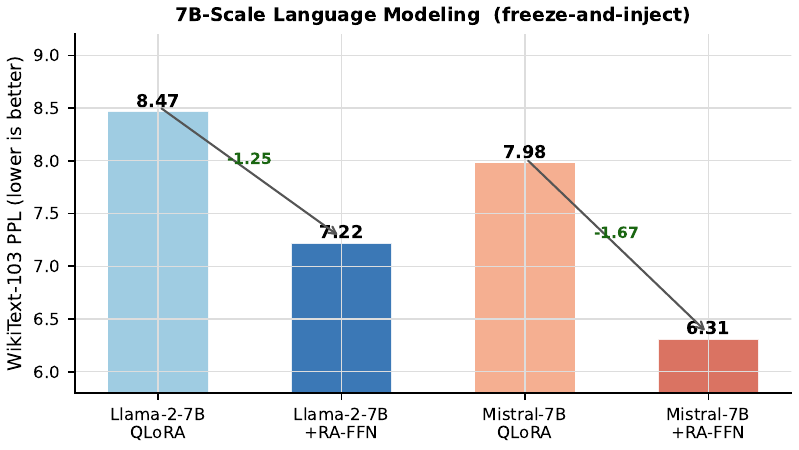}
  \caption{%
    \textbf{7B WikiText-103 perplexity} from the continued-pre-training runs quoted in
    Table~\ref{tab:7b-main} (footnote). Arrows annotate the perplexity drop from adding RA-FFN.}
  \label{fig:app-7b-ppl}
\end{figure}

Figures~\ref{fig:app-rrt-bars}--\ref{fig:app-7b-ppl}using the same numbers as
Tables~\ref{tab:rrt-main}, \ref{tab:lm}, \ref{tab:qa}, and~\ref{tab:7b-main}.
They mirror the main paper's claims: RRT closes most of the oracle gap
(Figure~\ref{fig:app-rrt-bars}); 110M-scale WikiText-103 and QA results
(Figure~\ref{fig:app-100m}); 7B benchmark $\Delta$s per backbone family
(Figure~\ref{fig:app-7b-compare}); and continued-pre-training perplexity at 7B
(Figure~\ref{fig:app-7b-ppl}), all aligned with Table~\ref{tab:7b-main}.

%===========================================================================
\section{RA-FFN Forward-Pass Algorithm}
\label{app:algorithm}
%===========================================================================

\begin{algorithm}[h]
\caption{Route-Aware FFN forward pass}
\label{alg:raffn}
\begin{algorithmic}[1]
  \REQUIRE attention output $\mathbf{y}\!\in\!\RR^{B\times L\times d}$,\;
           attention weights $\mathbf{A}\!\in\!\RR^{B\times H\times L\times L}$
  \ENSURE  updated representations $\mathbf{z}\!\in\!\RR^{B\times L\times d}$
  \FOR{$h=1,\dots,H$}
    \STATE $\boldsymbol{\alpha}^{(h)} \leftarrow \mathbf{A}_{:,h,:,:}$
    \STATE $s_1^{(h)} \leftarrow \max_j\alpha^{(h)}_{:,:,j}$
    \STATE $s_2^{(h)} \leftarrow {-}\sum_j\alpha^{(h)}_{:,:,j}
           \log(\alpha^{(h)}_{:,:,j}+\varepsilon)$
    \STATE $s_3^{(h)} \leftarrow \tfrac{1}{n}\sum_j
           \mathbf{1}[\alpha^{(h)}_{:,:,j}>1/n]$
    \STATE $\mathcal{I}^{(h)} \leftarrow \TopK(\boldsymbol{\alpha}^{(h)},\,k)$;\quad
           $s_4^{(h)} \leftarrow \tfrac{1}{k}\sum_{j\in\mathcal{I}^{(h)}}\mathbf{p}_j$
    \STATE $\mathbf{r}^{(h)} \leftarrow [s_1^{(h)};\,s_2^{(h)};\,s_3^{(h)};\,s_4^{(h)}]$
  \ENDFOR
  \STATE $\mathbf{r}\leftarrow[\mathbf{r}^{(1)};\,\cdots;\,\mathbf{r}^{(H)}]$
  \STATE $\tilde{\mathbf{y}} \leftarrow \mathbf{y} + W_r\,\mathbf{r}$
         \hfill\COMMENT{concatenate heads, then route; Eq.~\eqref{eq:rvec}}
  \STATE $\mathbf{u} \leftarrow W_2\,\mathrm{Drop}(\mathrm{GELU}(W_1\tilde{\mathbf{y}}))$
  \STATE $\mathbf{z} \leftarrow \mathrm{LN}(\mathbf{y} + \mathrm{Drop}(\mathbf{u}))$
  \RETURN $\mathbf{z}$
\end{algorithmic}
\end{algorithm}

%===========================================================================
\section{Routing Statistics under Tiled Attention}
\label{app:flash}
%===========================================================================

Algorithm~\ref{alg:raffn} reads the attention matrix $\mathbf{A}\in\RR^{B\times H\times L\times L}$.
FlashAttention~\citep{dao2022flashattention} does not write that matrix: it streams key and value tiles and keeps, for each query, a running logit maximum $m_i$ and a running log-sum-exp $\mathrm{LSE}_i$.
The four statistics in Eq.~\eqref{eq:maxw}--\eqref{eq:topk} depend on $\alpha_i=\mathrm{softmax}(z_i)$ and can be accumulated from the same tiles.
The definitions of $\bfy_i$ and $\mathbf{r}_i$ stay as in Eq.~\eqref{eq:rvec}.
The listing in Appendix~\ref{app:code} is the implementation that materializes $\mathbf{A}$.

\paragraph{Peak weight.}
The largest attention weight is already determined by the online softmax state,
\[
  s_1=\max_j\alpha_{ij}=\exp(m_i-\mathrm{LSE}_i).
\]

\paragraph{Entropy.}
In exact arithmetic, and without the stabilizer $\varepsilon$ of Eq.~\eqref{eq:ent},
\[
  s_2=\mathrm{LSE}_i-\sum_j\alpha_{ij}z_{ij},
\]
because $\log\alpha_{ij}=z_{ij}-\mathrm{LSE}_i$.
The inner product is one extra scalar per query. Alongside the usual running sum, maintain
\begin{align*}
  \ell_i &= \textstyle\sum_j\exp(z_{ij}-m_i), \\
  a_i &= \textstyle\sum_j\exp(z_{ij}-m_i)\,z_{ij}.
\end{align*}
When a new tile raises the running maximum from $m$ to $m'$, rescale $\ell_i$ and $a_i$ by $\exp(m-m')$ and add the tile contribution.
At the end of the row, the inner product equals $a_i/\ell_i$.

\paragraph{Top-$k$ positions.}
Softmax preserves order, so the top-$k$ indices of $\alpha_i$ are the top-$k$ indices of the logits $z_i$.
For the $k=3$ used throughout this paper, each query keeps a buffer of three (logit, index) pairs and merges that buffer with each arriving tile.
The buffer does not depend on the normalizer, and its length does not grow with $L$.
The statistic $s_4$ is the mean of $\mathbf{p}_j$ over those indices, as in Eq.~\eqref{eq:topk}.

\paragraph{Sparsity.}
The test $\alpha_{ij}>1/n$ is equivalent to $z_{ij}>\mathrm{LSE}_i-\log n$, and the threshold is known only after the row has finished.
A second pass over the same tiles counts how many logits exceed it.
The count is a scalar, and the pass still does not store $\mathbf{A}$.
This second pass is the accumulator to drop first if one statistic must be omitted: removing the sparsity statistic costs $1.8$ points of T1 accuracy, against $15.8$ points for the top-$k$ position statistic (Table~\ref{tab:ablation}).

The kernel then returns $(\bfy,\mathbf{r})$ rather than $\bfy$ alone or $(\bfy,\mathbf{A})$.
Extra state per query and head is a few scalars together with a length-$k$ index buffer.

%===========================================================================
\section{PyTorch Implementation of RA-FFN}
\label{app:code}
%===========================================================================

The pattern below is a drop-in FFN block after attention; it implements the
\textbf{default} head-concat formulation (Eq.~\eqref{eq:perhead_stats}--\eqref{eq:rvec}).
Our 7B runs (\S\ref{sec:scale}) use the same listing (full per-head concat into \texttt{r\_flat}).
Modern PyTorch Transformer implementations expose attention weights via \texttt{need\_weights=True}.

\begin{lstlisting}[caption={Complete Route-Aware FFN implementation in PyTorch.}]
class RouteAwareFFN(nn.Module):
    def __init__(self, d_model, d_ff, n_heads, topk=3, d_pos=16, dropout=0.1):
        super().__init__()
        self.n_heads  = n_heads
        self.topk     = topk
        self.pos_emb  = nn.Embedding(4096, d_pos)
        r_dim         = n_heads * (3 + d_pos)
        self.route_proj = nn.Linear(r_dim, d_model, bias=False)
        self.fc1      = nn.Linear(d_model, d_ff)
        self.fc2      = nn.Linear(d_ff,    d_model)
        self.act      = nn.GELU()
        self.drop     = nn.Dropout(dropout)
        self.norm     = nn.LayerNorm(d_model)

    def forward(self, y, attn_weights):
        # y            : [B, L, d]
        # attn_weights : [B, H, L, L]  (need_weights=True)
        alpha = attn_weights                             # [B, H, L, L]

        max_w    = alpha.max(dim=-1).values                      # [B, H, L]
        entropy  = -(alpha * (alpha + 1e-10).log()).sum(-1)
        sparsity = (alpha > 1.0 / alpha.size(-1)).float().mean(-1)
        topk_idx = alpha.topk(self.topk, dim=-1).indices
        topk_emb = self.pos_emb(topk_idx).mean(dim=3)            # [B, H, L, d_pos]

        r_h = torch.cat([max_w.unsqueeze(-1),
                         entropy.unsqueeze(-1),
                         sparsity.unsqueeze(-1),
                         topk_emb], dim=-1)                       # [B, H, L, 3+d_pos]

        r_flat = r_h.transpose(1, 2).reshape(y.size(0), y.size(1), -1)  # [B,L,H*(3+d_pos)]
        y_tilde = y + self.route_proj(r_flat)
        out     = self.fc2(self.drop(self.act(self.fc1(y_tilde))))
        return self.norm(y + self.drop(out))
\end{lstlisting}

%===========================================================================
\section{Full Proofs}
\label{app:proofs}
%===========================================================================

\noindent Complete proofs for the statements in \S\ref{sec:theory} follow, together with
Corollary~\ref{cor:geom_lower} and further remarks on $c_J$, scaling of $\lambda_{n-1}(\mathcal{S})$, and practical scope.

\phantomsection\label{rem:arch-rank}%
\paragraph{Remark (architectural rank condition).}
The relevant matrix is the per-head value matrix
$V_h \in \mathbb{R}^{d_h \times n}$, where $d_h = d/H$, not the full projection
matrix $W_V \in \mathbb{R}^{d \times d}$. By the rank-nullity theorem,
$\mathrm{rank}(V_h) \leq d_h$. Therefore the condition
$\mathrm{rank}(V_h) \leq n-2$ is automatically satisfied whenever
$n \geq d_h + 2$:
\begin{itemize}[noitemsep,topsep=2pt]
  \item \textbf{BERT-Base} ($H=12$, $d=768$): $d_h = 64$.
        Condition holds for $n \geq 66$.
        All experiments use $n \in \{64,128,256,512\}$; the null space has dimension
        $k \geq n - 1 - d_h \geq 63$ at $n=128$.
  \item \textbf{Llama-2-7B / Mistral-7B} ($H=32$, $d=4096$): $d_h = 128$.
        Condition holds for $n \geq 130$.
        All 7B experiments use $n=512$, giving $k \geq 383$.
\end{itemize}
This is an exact algebraic guarantee, independent of training dynamics or
embedding geometry. The prior concern about ``$n \leq d$'' conflated the full
model dimension $d$ with the per-head dimension $d_h = d/H$; the correct
comparison is $n$ vs.\ $d_h$, which favours rank deficiency by a wide margin in
all standard architectures.

Beyond this exact null space, $V_h$ also exhibits spectral concentration:
Appendix~A reports $r_{\mathrm{eff}} \approx 18$--$23 \ll d_h = 64$ for
BERT-Base, meaning many directions outside the null space are also near-null.
Proposition~\ref{prop:near_collision} and
Corollary~\ref{cor:near_collision_sigma} quantify this supplementary
near-collision effect via $\sigma_{\min}(V_h P_H)$; it is additional to, not a
substitute for, the exact null-space guarantee above.

\begin{proof}[Proof of Theorem~\ref{thm:fiber}]
  Any $\bfalpha'\in F_{\bfalpha}$ satisfies $\bfV(\bfalpha'-\bfalpha)=\mathbf{0}$
  and $\mathbf{1}^\top(\bfalpha'-\bfalpha)=0$, so $\bfalpha'-\bfalpha\in K$.
  Conversely, $\bfalpha+\bfdelta\in\Delta^{n-1}$ for every $\bfdelta\in K$ with
  $\|\bfdelta\|_\infty$ sufficiently small (since $\bfalpha\in\operatorname{int}(\Delta^{n-1})$).
  Hence $F_{\bfalpha}=(\bfalpha+K)\cap\Delta^{n-1}$, a translate of $K$ intersected
  with a full-dimensional polytope. This intersection is convex and has dimension
  at most $k=\dim(K)$. Because $r\le n-2$, we have $k\ge 1$, and the local
  segment argument around interior points shows dimension at least $1$.
  Equality to $k$ holds whenever $\bfalpha+K$ intersects the simplex away from
  boundary-active constraints, which is a dense open condition in the interior.
\end{proof}

\begin{proof}[Proof of Proposition~\ref{prop:near_collision}]
  Existence of $\bfdelta^\star$ follows from compactness of the unit sphere in
  $H$ and attainment of the minimum singular value of $\bfV P_H$.
  Since $\mathbf{1}^\top\bfdelta^\star=0$, both $\bfalpha^\pm$ remain in the affine
  simplex hyperplane; positivity holds for the stated $t$ range.
  With $\bfalpha_0$ uniform and unique extrema of $\bfdelta^\star$,
  $\arg\max(\bfalpha_0+t\bfdelta^\star)=i$ and
  $\arg\max(\bfalpha_0-t\bfdelta^\star)=m$.
  Finally, linearity gives
  $\bfV(\bfalpha^+-\bfalpha^-)=2t\bfV\bfdelta^\star$.
\end{proof}

\begin{proof}[Proof of Theorem~\ref{thm:main}]
  Let $\bfdelta\in K$, $\bfdelta\neq\mathbf{0}$.  Since
  $\mathbf{1}^\top\bfdelta=0$ and $\bfdelta\neq\mathbf{0}$, there exist indices
  $i=\arg\max_j\delta_j$ and $m=\arg\min_j\delta_j$ with $\delta_i>\delta_m$,
  hence $i\neq m$.  If multiple indices achieve the max or min of $\bfdelta$,
  choose $i$ and $m$ to be any one representative from each set; the argument
  below applies to the generic choice of $\bfdelta$ for which the argmax and
  argmin are unique (a full-measure condition in $K$).

  \smallskip\noindent\textbf{Step 1:} Constructing a collision pair.
  Set $\bfalpha_0=(1/n,\ldots,1/n)$ and $t^*=(n\|\bfdelta\|_\infty)^{-1}>0$.
  For every $t\in(0,t^*)$, define
  $\bfalpha(t):=\bfalpha_0+t\bfdelta$ and $\bfalpha'(t):=\bfalpha_0-t\bfdelta$.
  Since $\|t\bfdelta\|_\infty < 1/n$, both vectors lie in $\Delta^{n-1}$.
  Because $\bfdelta\in\ker(\bfV)$:
  \[
    \bfV\bfalpha(t)=\bfV\bfalpha_0+t\bfV\bfdelta=\bfV\bfalpha_0
    =\bfV\bfalpha'(t).
  \]

  \smallskip\noindent\textbf{Step 2:} Verifying distinct dominant sources.
  For $\bfalpha(t)$: component $\alpha(t)_j = 1/n + t\delta_j$, so
  $\alpha(t)_i - \alpha(t)_j = t(\delta_i-\delta_j) > 0$ for all $j\neq i$
  (since $i$ is the unique maximizer of $\bfdelta$), giving $f^*(\bfalpha(t))=i$.
  For $\bfalpha'(t)$: component $\alpha'(t)_j = 1/n - t\delta_j$, so
  $\alpha'(t)_m - \alpha'(t)_j = t(\delta_j-\delta_m) > 0$ for all $j\neq m$
  (since $m$ is the unique minimizer of $\bfdelta$), giving $f^*(\bfalpha'(t))=m\neq i$.
  Hence $(\bfalpha(t),\bfalpha'(t))$ is a collision pair with distinct, well-defined
  dominant sources for every $t\in(0,t^*)$.

  \smallskip\noindent\textbf{Step 3:} Positive measure.
  Perturbing $\bfalpha_0$ by $\varepsilon\bfu$ for $\bfu\in K^\perp
  \cap\{\mathbf{1}^\top\bfu=0\}$, $\|\bfu\|\leq\varepsilon_0$, yields
  $\bfalpha_\bfu(t)=\bfalpha_0+\varepsilon\bfu+t\bfdelta$ and
  $\bfalpha'_\bfu(t)=\bfalpha_0+\varepsilon\bfu-t\bfdelta$, which still satisfy
  $\bfV\bfalpha_\bfu(t)=\bfV\bfalpha'_\bfu(t)$ (since $\bfV\bfdelta=0$) and
  lie in $\Delta^{n-1}$ for small enough $\varepsilon_0,t^*$.
  The strict argmax of $\bfalpha_\bfu(t)$ remains $i$ (and of $\bfalpha'_\bfu(t)$
  remains $m$) for $t>2\varepsilon_0\|\bfu\|/(\delta_i-\delta_j^{\max})$,
  where the denominator is the minimum margin.
  Let $\{\mathbf{e}_1,\ldots,\mathbf{e}_{n-2}\}$ be a basis of
  $K^\perp\cap\{\mathbf{1}^\top\bfu=0\}$. The parameterization
  $(\mathbf{c},t)\mapsto \bfalpha_0+\varepsilon\sum_{j=1}^{n-2}c_j\mathbf{e}_j+t\bfdelta$
  has Jacobian columns $\{\varepsilon\mathbf{e}_1,\ldots,\varepsilon\mathbf{e}_{n-2},\bfdelta\}$.
  Since $\bfdelta\in K$ while each $\mathbf{e}_j\in K^\perp\cap H$, we have
  $\bfdelta\perp \operatorname{span}\{\mathbf{e}_j\}_{j=1}^{n-2}$, hence these columns
  are linearly independent and the Jacobian has full rank $n-1$.
  As $u$ ranges over a $(n-2)$-dimensional ball in
  $K^\perp \cap \{{\bf 1}^\top u = 0\}$ and $t$ over $(0, t^*)$, consider the
  affine map $(u, t) \mapsto \alpha_u(t) = \alpha_0 + \varepsilon u + t\delta$.
  Its Jacobian columns are
  $\{\varepsilon e_{u_1}, \ldots, \varepsilon e_{u_{n-2}}, \delta\}$.
  Since $\delta \in K = \ker(V) \cap H$ and $u \in K^\perp$, we have
  $\delta \perp K^\perp$, so $\delta$ is linearly independent of every $e_{u_j}$.
  Therefore the Jacobian has rank $n-1$, and the image
  $\{\alpha_u(t)\}$ is an $(n-1)$-dimensional set contained in $S$,
  giving $\lambda_{n-1}(S) > 0$.
\end{proof}

\begin{corollary}[Geometric lower bound from the explicit construction]
  \label{cor:geom_lower}
  Under the assumptions of Theorem~\ref{thm:main}, there exist
  $\varepsilon_0>0$ and a construction-dependent Jacobian constant $c_J>0$ such
  that
  \[
    \lambda_{n-1}(\mathcal{S})
    \;\ge\;
    c_J \cdot \lambda_{n-2}\!\bigl(B^{n-2}_{\varepsilon_0}\bigr)\cdot t^*,
    \qquad
    t^*=(n\|\bfdelta\|_\infty)^{-1},
  \]
  where $B^{n-2}_{\varepsilon_0}$ is the $(n-2)$-ball used in Step~3 of the
  proof of Theorem~\ref{thm:main}. Consequently, for
  $\bfalpha\sim\mathrm{Unif}(\Delta^{n-1})$ and any measurable
  $g:\RR^d\to[n]$,
  \[
    \Pr[g(\bfV\bfalpha)\neq f^*(\bfalpha)]
    \;\ge\;
    \frac{c_J\,\lambda_{n-2}(B^{n-2}_{\varepsilon_0})\,t^*}
         {2\,\lambda_{n-1}(\Delta^{n-1})}
    \;>\;0.
  \]
\end{corollary}

\begin{remark}[On the scale of $c_J$]
  The constant $c_J$ is not an arbitrary slack term: it is induced by the local
  Jacobian of the chart used in Step~3 of Theorem~\ref{thm:main}. By the inverse
  function theorem, $c_J$ can be lower-bounded by the minimum singular value of
  that Jacobian on a compact neighborhood. In our explicit construction, this
  bound depends on the dominant-source margin (driven by $\delta_i-\delta_m>0$)
  and is therefore, in principle, computable once $\bfdelta$ is fixed.
\end{remark}

\begin{proof}[Proof of Theorem~\ref{thm:separation}]
  \noindent\textbf{Lower bound.}
  By Theorem~\ref{thm:main}, $\mathcal{S}$ has positive measure and is
  symmetric on the full-measure subset where both members of each
  collision pair have unique dominant sources: if $\bfalpha\in\mathcal{S}$ with
  partner $\bfalpha'$, then $\bfalpha'\in\mathcal{S}$ with partner $\bfalpha$.
  For any $\bfalpha\in\mathcal{S}$ let $\bfalpha'$ be a collision partner with
  $f^*(\bfalpha)\neq f^*(\bfalpha')$.
  Since $g(\bfV\bfalpha)=g(\bfV\bfalpha')$ (identical inputs), $g$ assigns
  the same label to both, erring on at least one:
  \[
    \mathbf{1}\bigl[g(\bfV\bfalpha)\neq f^*(\bfalpha)\bigr]
    +\mathbf{1}\bigl[g(\bfV\bfalpha')\neq f^*(\bfalpha')\bigr]\;\geq\;1.
  \]
  Averaging over $\bfalpha\in\mathcal{S}$ gives
  $\Pr\bigl[g(\bfV\bfalpha)\neq f^*(\bfalpha)\mid\bfalpha\in\mathcal{S}\bigr]\geq\tfrac{1}{2}$,
  and therefore
  $\Pr[g(\bfV\bfalpha)\neq f^*(\bfalpha)]
  \geq \tfrac{1}{2}\,\lambda_{n-1}(\mathcal{S})/\lambda_{n-1}(\Delta^{n-1})>0$.

  \smallskip\noindent\textbf{Strict error reduction with routing statistics.}
  Suppose $\phi(\bfalpha)\neq\phi(\bfalpha')$ for a positive-measure set
  $\mathcal{S}_\phi\subseteq\mathcal{S}$ of collision pairs.
  For any $(\bfalpha,\bfalpha')\in\mathcal{S}_\phi$, the extended input
  $(\bfV\bfalpha,\phi(\bfalpha))$ differs from $(\bfV\bfalpha',\phi(\bfalpha'))$,
  so the Bayes-optimal measurable classifier can separate a strictly larger
  fraction of these pairs than any classifier that observes only $\bfV\bfalpha$.
  Averaging the error reduction over $\mathcal{S}_\phi$ (which has positive measure)
  yields strictly lower Bayes error with input
  $(\bfV\bfalpha,\phi(\bfalpha))$ than with $\bfV\bfalpha$ alone under the
  unrestricted Bayes class.
  Note that perfect recovery requires $\phi$ to resolve all collisions
  in $\mathcal{S}$; the "Moreover" clause establishes only that any nonzero
  resolution of collision pairs produces a strict improvement. Finite-capacity
  parametrizations may realize only part of this Bayes gain.
\end{proof}

\paragraph{Remark (scaling with rank deficiency).}
We do not claim monotonic growth of
$\lambda_{n-1}(\mathcal{S})$ as a function of $k$ alone: the measure depends on
the geometry of $K$ relative to $\Delta^{n-1}$. What Theorem~\ref{thm:separation}
guarantees is strictly positive Bayes error whenever
$\mathrm{rank}(V_h) \leq n-2$, a condition structurally guaranteed by the
per-head dimensionality of standard multi-head attention (Remark~\ref{rem:arch-rank}). In BERT-Base ($n = 128$, $H = 12$, $d_h = 64$), the
per-head value matrix $V_h \in \mathbb{R}^{64 \times 128}$ satisfies
$\mathrm{rank}(V_h) \leq d_h = 64$ by rank-nullity, guaranteeing a routing
null space of dimension $k \geq n - 1 - d_h = 63$ (over 49\% of routing
degrees of freedom) before any FFN computation.

Beyond this structural floor, Appendix~A reports
$r_{\mathrm{eff}} \approx 18$--$23 \ll d_h$; taking
$r_{\mathrm{eff}} \approx 20$ as a rough proxy suggests an estimated
$k_{\mathrm{eff}} \approx n - 1 - r_{\mathrm{eff}} \approx 107$ near-null
directions (over 84\%). We treat this 107 figure as a practical
identifiability-loss estimate rather than an exact algebraic count, since it
mixes spectral and algebraic notions of rank. Proposition~\ref{prop:near_collision}
and Corollary~\ref{cor:near_collision_sigma} formalize this supplementary
near-collision effect via $\sigma_{\min}(V_h P_H)$.

\paragraph{Practical scope.}
Theorems~\ref{thm:fiber}--\ref{thm:separation} apply whenever $\mathrm{rank}(V_h) \leq n-2$. As in Remark~\ref{rem:arch-rank}, this holds exactly and
structurally in standard multi-head attention for any input with $n > d_h = d/H$,
and it holds in all experiments reported in this paper. The null space $K$ has
dimension $k \geq n-1-d_h$: at least $63$ for BERT-Base at $n=128$, and at least
$383$ for the 7B models at $n=512$.

Proposition~\ref{prop:near_collision} and
Corollary~\ref{cor:near_collision_sigma} characterise the additional
near-collision effect arising from spectral concentration beyond the null space
(i.e., small but nonzero singular values of $V_h P_H$). These two phenomena are
cumulative: the exact null space guarantees the existence of perfect collisions,
while near-null singular directions contribute further approximate collisions.
Reporting $\sigma_{\min}(V_h P_H)/\sigma_1(V_h)$ alongside $r_{\mathrm{eff}}$
(as recommended in Appendix~A) quantifies the combined severity.

\end{document}